%% file: main.tex
\documentclass[sigconf,nonacm]{aamas}

\usepackage{bm}

\input{math_commands}

\usepackage{subcaption}
\usepackage{multirow}
\usepackage{colortbl}
\definecolor{LightGray}{rgb}{0.93, 0.93, 0.93}

\usepackage[textsize=tiny, textwidth=0.6in, disable]{todonotes}

\usepackage{balance} %

\usepackage{booktabs}
\usepackage{multirow}
\usepackage{graphicx}
\usepackage{float}
\usepackage{placeins}

\doi{}

\makeatletter
\gdef\@copyrightpermission{
  \begin{minipage}{0.2\columnwidth}
   \href{https://creativecommons.org/licenses/by/4.0/}{\includegraphics[width=0.90\textwidth]{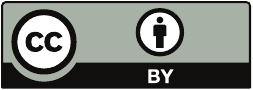}}
  \end{minipage}\hfill
  \begin{minipage}{0.8\columnwidth}
   \href{https://creativecommons.org/licenses/by/4.0/}{This work is licensed under a Creative Commons Attribution International 4.0 License.}
  \end{minipage}
  \vspace{5pt}
}
\makeatother

\setcopyright{ifaamas}
\acmConference[AAMAS 2027]{Proceedings of the 26th International Conference on Autonomous Agents and Multiagent Systems (AAMAS 2027)}{3--7 May 2027}{Hanoi, Vietnam}{M.~Baldoni, F.~Fang, W.~Yeoh, N.~Yorke-Smith (eds.)}
\copyrightyear{2027}
\acmYear{2027}
\acmDOI{}
\acmISBN{}

\acmSubmissionID{2633}

\submissionType{Research Paper Track}

\title[Generalist Policy for the $k$-Server Problem on Graphs using Deep Reinforcement Learning with Action-Value Decomposition]{Generalist Policy for the $k$-Server Problem on Graphs using Deep Reinforcement Learning with Action-Value Decomposition}

\author{Iliyas Bektas}
\orcid{0009-0000-7894-4085}
\affiliation{
  \institution{Pennsylvania State University}
  \city{University Park}
  \country{United States}}
\email{ifb5104@psu.edu}

\author{Ayan Mukhopadhyay}
\orcid{0000-0002-8355-0950}
\affiliation{
  \institution{William \& Mary}
  \city{Williamsburg}
  \country{United States}}
\email{amukhopadhyay@wm.edu}

\author{Aron Laszka}
\orcid{0000-0001-7400-2357}
\affiliation{
  \institution{Pennsylvania State University}
  \city{University Park}
  \country{United States}}
\email{laszka@psu.edu}

\begin{abstract}
The \textit{online $k$-server problem on graphs} is a fundamental computational problem that can model a wide range of real-world tasks, such as dispatching ambulances to serve accidents or taxis to ride requests. While most prior work on the $k$-server problem focused on online algorithms, reinforcement learning (RL) promises policies that require low computational effort during execution, which is critical in time-sensitive applications. However, no existing RL method scales beyond small problem instances. To address this gap, we introduce \textit{generalist policies} for the $k$-server problem. A generalist policy is trained once and can then be applied without retraining to graphs of any size, with any edge lengths, directed or undirected, and with any number of servers, which is crucial in applications where environmental conditions and the set of available resources may change over time. We achieve this by introducing a novel architecture that decomposes the action-values of a policy into \textit{global and local terms}, estimated from a shared graph-convolution backbone. Using the exact optimal action-values of small instances, we show empirically that the choice between actions depends mostly on information available to the local term, which is why a policy trained on small graphs performs well on graphs of any size. We evaluate generalist policies experimentally on a variety of graph classes against well-established baselines, demonstrating their performance, transferability, and practical utility.
\end{abstract}

\keywords{$k$-Server Problem; Deep Reinforcement Learning; Graph Neural Networks; Generalization; Online Algorithms; Resource Dispatch}

\usepackage[capitalize, noabbrev]{cleveref}

\newif\iffullversion
\fullversiontrue %
\newcommand{\appref}[2]{\iffullversion\cref{#1}\else #2 of the full version~\cite{bektas2027fullversion}\fi}

\begin{document}

\maketitle

\input{intro_short}

\input{model}

\input{approach}

\input{numerical}

\input{related}

\input{concl}

\begin{acks}
This material is based upon work supported by the National Science Foundation under Award Nos.~2542543 and~2619576 and by the \hbox{Department} of Energy under Award No.~DE-EE0011188. Any opinions, findings and conclusions or recommendations expressed in this material are those of the authors and do not necessarily reflect the views of the National Science Foundation or the Department of~Energy.
\end{acks}

\iffullversion\else\balance\fi %
\bibliographystyle{ACM-Reference-Format}
\bibliography{main}

\iffullversion
\clearpage
\appendix

\crefalias{section}{appendix}
\crefalias{subsection}{subappendix}
\renewcommand{\topfraction}{0.9}\renewcommand{\dbltopfraction}{0.9}\renewcommand{\bottomfraction}{0.8}
\renewcommand{\textfraction}{0.05}\renewcommand{\floatpagefraction}{0.5}\renewcommand{\dblfloatpagefraction}{0.7}
\setcounter{topnumber}{4}\setcounter{dbltopnumber}{4}\setcounter{bottomnumber}{2}\setcounter{totalnumber}{6}

\input{appendix}
\fi

\end{document}

%% file: math_commands.tex
\def\eqref#1{equation~\ref{#1}}

\def\1{\bm{1}}

\def\vh{{\bm{h}}}

\def\vp{{\bm{p}}}

\def\vs{{\bm{s}}}

\def\vw{{\bm{w}}}
\def\vx{{\bm{x}}}

\def\evp{{p}}

\def\evw{{w}}
\def\evx{{x}}

\def\mA{{\bm{A}}}

\def\mD{{\bm{D}}}

\def\mH{{\bm{H}}}
\def\mI{{\bm{I}}}

\def\mS{{\bm{S}}}

\def\mW{{\bm{W}}}

\DeclareMathAlphabet{\mathsfit}{\encodingdefault}{\sfdefault}{m}{sl}
\SetMathAlphabet{\mathsfit}{bold}{\encodingdefault}{\sfdefault}{bx}{n}

\def\gA{{\mathcal{A}}}

\def\gE{{\mathcal{E}}}

\def\gG{{\mathcal{G}}}

\def\gN{{\mathcal{N}}}

\def\gS{{\mathcal{S}}}

\def\sN{{\mathbb{N}}}

\def\sR{{\mathbb{R}}}

\def\emH{{H}}

\DeclareMathOperator*{\argmax}{arg\,max}

%% file: intro_short.tex
\section{Introduction}
\label{sec:intro}

The $k$-server problem is one of the most fundamental problems in %
online algorithms and competitive analysis~\citep{manasse1988competitive,manasse1990competitive,bertsimas2019k}. 
\citet{koutsoupias2009k} claims that it is ``perhaps the most influential online problem'' in computer science. The problem setting is surprisingly simple: given a metric space or a weighted graph and $k$ mobile \textit{servers}, the task is to move %
the servers to the locations of \textit{requests} that appear over time at arbitrary points in the metric space (or the graph). 
At each time step, a request appears, and the decision-maker must immediately dispatch a server to serve the request. It is usually assumed that a new request arrives only after the previous request is served~\citep{bertsimas2019k}. The objective is to minimize the distance traveled by the servers over time. There are two canonical versions of the problem: the \textit{online} version, where the decision-maker must dispatch a server based on the current request and past requests, and the \textit{offline} version, where the decision-maker knows the sequence of all the requests %
in advance. Despite its apparent simplicity, %
the $k$-server problem acts as a rich framework for in-depth analysis of many online problems (e.g., paging and caching~\citep{bertsimas2019k}, network analysis~\citep{alon1995graph}, dynamic resource allocation~\citep{mukhopadhyay2016optimal}, and manufacturing~\citep{privault2000k}).

In the offline setting, the problem can be reduced to
a network flow problem and solved efficiently~\citep{chrobak1991new,bertsimas2019k}. 
These offline solutions can be used to gauge the efficacy of online approaches: a major part of prior work on the online $k$-server problem focuses on establishing \textit{competitive ratios}, %
defined as the worst-case ratio between the performance of an online algorithm and the optimal offline solution. 
One of the most well-known online approaches is the Work Function Algorithm (WFA), which combines %
a {strategic} view, considering past requests, and a {tactical} greedy view, considering the current request. Many approaches have built upon %
WFA, e.g., the Holistic Adaptive Robust Optimization (HARO) algorithm combines adaptive robust optimization techniques with WFA~\citep{bertsimas2019k}. However, HARO is designed for continuous spaces and not for graphs. %
It is worth pointing out that several simple algorithms that are not competitive (e.g., a greedy algorithm that always dispatches the nearest server to a request) often work reasonably well in practice~\citep{bertsimas2019k}.

We focus on the stochastic $k$-server  problem~\citep{dehghani2017stochastic}, where the arrival of requests %
is governed by 
a \textit{known probability distribution}.\footnote{Our problem is slightly different from \citet{dehghani2017stochastic}; however, the broader framework of stochastic $k$-server problems subsumes our problem setting.} This setting is %
motivated by practical problems of dynamic resource allocation under uncertainty, 
e.g., dispatching ambulances to emergency calls~\cite{schmid2012solving,jagtenberg2017dynamic}, allocating emergency responders ahead of incidents~\citep{mukhopadhyay2016optimal,sivagnanam2024multi}, or dispatching substitute buses to disrupted transit trips~\cite{talusan2025end}.
Knowledge of the arrival distribution is fairly common in real-world applications~\cite{alonso2017predictive,bent2004scenario,han2024forecasting,sivagnanam2022offline}. 
Consider the problem of %
allocating taxi vehicles to trip requests from passengers~\cite{wilbur2022online}; in this scenario, the arrival distribution can be empirically approximated using historical data of passenger requests, or even from the requests observed so far (\appref{sec:numerical_unknown_arrival}{Appendix~J}). Naturally, in real-world use cases, decisions must be made in an online manner, i.e., the exact sequence of requests is not known in advance. As a result, we focus on the online version of the problem.

We view the $k$-server problem as %
a \textit{sequential decision-making problem under uncertainty}, where one must optimize dispatch decisions over time to minimize the expected distance traveled by the servers; the expectation is taken with respect to %
the arrival distribution of requests. %
We model the $k$-server problem as a Markov decision process (MDP). Our goal is to leverage the known arrival distribution and the graph topology to learn an optimal policy (i.e., a mapping from an arbitrary {state} of the environment to a dispatch decision). Once a policy is learned, it can be used to make decisions online as requests arrive in a stochastic manner. 
We note that the $k$-server problem has been modeled as an MDP before: \citet{lins2019deep} modeled the $k$-server problem as an MDP by transforming it to a visual task. %
However, this prior work has significant limitations, both in terms of scalability and transferability. 
The approach of \citet{lins2019deep} does not scale to graphs of non-trivial size, and the trained policies cannot be transferred to other graph instances, hence requiring re-training if the graph topology changes.

In contrast, 
we seek to learn a \textit{generalist policy} that is trained once and can then be applied to graphs of any size, with any edge lengths, directed or undirected, with any number of servers, and with any request arrival distribution. Learning a generalist policy is critical for practical applications; e.g., consider the problem of dispatching emergency responders %
on a road network. %
In this application, traffic conditions can change the travel times along the edges of the graph, and the travel time between two intersections may differ by direction (e.g., due to one-way streets or congestion in one direction); some roads might even close down, altering the topology of the graph. Furthermore, the number of available vehicles and the demand may vary over time, and the same policy may be needed for road networks of different sizes. While re-training a policy for each such change would be computationally expensive, a generalist policy can be applied without additional training.

We make two main contributions: \textbf{(1)} %
the first scalable approach for learning generalist policies for the $k$-server problem, which are trained once and can then be applied to graphs of any size, with any edge lengths, directed or undirected, with any number of servers, and with any request arrival distribution; and \textbf{(2)} a \textbf{novel policy architecture that decomposes the action-value function of the $k$-server MDP into global and local functions}, with a shared backbone, based on the graph structure.
Naturally, learning generalist policies faces several challenges, a major bottleneck being the enormously large state space. %
The global-local decomposition addresses this challenge: it enables us to learn policies efficiently (as demonstrated by our experimental results) 
and to apply trained policies to arbitrarily large graphs, 
since the choice between servers is made by the local term, which relies only on local structural and state information. 
Using the exact optimal action values of small instances, we show that the comparison between servers indeed depends mainly on information available to the local term.
To ensure transferability, we introduce a \textbf{novel joint representation of MDP instances (i.e., graphs with their edge lengths and directions, and arrival distributions) and states for the $k$-server problem}.
This joint representation of MDP
instances and states enables us to train generalist policies that
are transferable between graphs, which is critical
for practical applications (e.g., in the transportation domain, a
generalist policy does not need to be re-trained when a road is
closed).
To our knowledge, \textbf{despite almost four decades of prior work on the $k$-server problem, our work is the first to address these challenges}.

%% file: model.tex
\section{$k$-Server Problem on Graphs}
\label{sec:model}

\subsection{Problem Setting}
\label{sec:problem_setting}

We begin by formally introducing the stochastic $k$-server problem on graphs (a summary of notation is presented in \appref{table:symbols}{Table~2}). We consider a (strongly) connected graph $\gG = \langle\gN, \gE\rangle$, where $\gN$ is the set of nodes and $\gE$ is the set of edges, which may be directed, and each edge $(u, v) \in \gE$ has a length $\ell_{uv} > 0$. We let $n = |\gN |$.
We use $d(u,v)$ to denote the shortest path distance (i.e., sum of edge lengths) from node $u$ to node $v$, where $u,v \in \gN$; for directed graphs, $d(u,v)$ may differ from $d(v,u)$, and for unit edge lengths, $d(u,v)$ is the number of edges.
We consider discrete time steps $t = 0, 1, 2, \ldots$. Requests arrive at the nodes of the graph according to a known probability distribution $\vp$, where $\evp_{v}$ denotes the probability of a request arriving at node $v \in \gN$. 
We denote the sequence of requests by $\{\sigma^{0}, \sigma^{1}, \sigma^{2}, \ldots\}$, where $\sigma^{t} \in \gN$ is the location (i.e., a node of the graph) of the request at time $t$. We use $\vx^t = \{\evx^t_1, \dots, \evx^t_i, \dots, \evx^t_k\}$ to denote the locations of the $k$ servers in time step~$t$, where $\evx^t_i  \in \gN$ is the location of the $i$-th server.

\subsection{Model}

We model the $k$-server problem as a Markov decision process (MDP). An MDP can be described by the tuple
$\langle\gS, \gA, \rho, r\rangle$ where $\gS$ is the set of states, %
$\gA$ is the set of actions, $\rho$ is the state transition function with $\rho_a(\vs, \vs')$ being the probability with which the process transitions from state $\vs$ to state~$\vs'$ when action $a$ is taken, and $r$ represents the reward function with $r(\vs, a)$ being the reward for taking action $a$ in state $\vs$. In our  setting, the MDP is defined as follows.

\emph{States.}
The state $\vs^t \in \gS$ %
at time step $t$ is represented by a tuple $\langle\vx^t, \sigma^t\rangle$, where $\vx^t$ are the locations of the $k$ servers (before dispatching one of them to serve the request), and $\sigma^t$ is the location of the~request.
For the initial state $\vs^0$, both the locations of the $k$ servers $\vx^0$ and of the first request $\sigma^0$ are chosen uniformly at random
(ensuring that no two servers occupy the same location).

\emph{Actions.}
At each time step $t$, the agent chooses an action $a^t \in \gA$ that %
moves one of the servers to serve the current request $\sigma^t$. The action space $\gA$ is represented as
$ a^t \in \{1, 2, \ldots, k\}$
where $a^t = j$ specifies the action of moving the $j$-th server at time step $t$. 
In other words, the action~$a^t$ denotes the index of the server that is moved to serve the request at time $t$. If the request arrives at the same location as one of the servers, the action is simply dispatching that server to fulfill the request. As is standard for the $k$-server problem, we assume that the next request arrives only after the current request is served~\citep{bertsimas2019k}.

\emph{Reward Function.}
We model the reward function $r(\vs^t, a^t)$ as the negative of the distance traveled by the chosen server to serve the request, i.e.,
$ r(\vs^t, a^t) = -d(x^{t}_{a^t}, \sigma^t)$,
where $d(x^{t}_{a^t}, \sigma^t)$ is the shortest path distance from the location $x^{t}_{a^t}$ of the chosen server $a^t$ at time~$t$ to the location $\sigma^t$ of the request (see \cref{sec:problem_setting}).

\emph{Transition Function.}
Given a state $\vs^t = \langle\vx^t, \sigma^t\rangle$ and an action $a^t$, two changes occur as the process transitions to time $t+1$.
First, the location of server $a^t$ changes to the location of the request that it is dispatched to serve, i.e., its location changes to $\sigma^t$.
Second, a new request $\sigma^{t+1}$ arrives at random according to the probabilities $\vp$, resulting in a new state $\vs^{t+1} = \langle\vx^{t+1}, \sigma^{t+1}\rangle$. Note that $\vx^{t+1}$ is identical to $\vx^t$ except for its $a^t$-th element, which is $\sigma^t$.
Formally, for $\vs = \langle\vx, \sigma\rangle$ and $\vs' = \langle\vx', \sigma'\rangle$, the transition function is $\rho_a(\vs, \vs') = \evp_{\sigma'}$ if $\vx'$ is identical to $\vx$ except for its $a$-th element, which is $\sigma$, and $\rho_a(\vs, \vs') = 0$ otherwise.

\emph{Optimal Policy.} 
A policy $\pi: \gS \mapsto \gA$ is a mapping from states to actions. 
The goal is to find an optimal policy $\pi^{*}$, which 
maximizes the expected sum of discounted rewards:
\begin{equation*}
\textstyle
\pi^{*} = \argmax_{\pi} \mathbb{E} \Big[ \sum_{t=0}^{\infty} \gamma^{t} \cdot r\big(\vs^t, \pi(\vs^t)\big) \Big] ,
\end{equation*}
where the expectation is over the initial state $\vs^0$ and the future states $\vs^t$, which are drawn according to the state transition function $\rho$ under policy $\pi$ (the only randomness in $\rho$ is the arrival of new requests, which follow $\vp$),
and $\gamma \in (0, 1)$ is a temporal discount factor.
In our case, since we model rewards as the negative of the distance traveled by the servers, the agent actually accrues a \textit{cost}, which we seek to minimize.

\emph{Transferability.} 
An instance of this MDP is defined by the graph $\gG$ (i.e., its topology, edge lengths, and edge directions), the number of servers $k$, and the arrival probabilities $\vp$.
Our goal is to learn a generalist policy $\pi(\gG, k, \vp; \vs^t)$ that can perform well on an entire class of MDP instances.
Formally, we assume that there exists a probability distribution $\mathcal{D}$ from which each training MDP instance $\langle\gG, k, \vp\rangle$ is drawn.
Our goal is to introduce a method that, given a set of training MDPs drawn from distribution $\mathcal{D}$, can find a generalist policy $\pi$ that performs near-optimally on new MDP instances, including instances that are not drawn from~$\mathcal{D}$ (e.g., larger graphs). 
\textit{Note that this problem setting goes beyond the standard setting for reinforcement learning, which deals with training a policy for a specific MDP (i.e., specific environment).}

%% file: approach.tex
\section{Proposed Computational Approach}
\label{sec:approach}

\subsection{Background}

\input{figures/architecture}

\paragraph{DQN with Experience Replay and Target Network}

We employ the classical Deep Q-Network (DQN) approach as our learning algorithm~\citep{mnih2013playing}, incorporating two key techniques: experience replay and target network~\citep{mnih2015human,van2016deep}.\footnote{We use classical DQN to ensure a fair comparison with the learning-based baseline proposed by \citet{lins2019deep}. We also compared it to training the same architecture with Double DQN, a Rainbow-style variant~\citep{hessel2018rainbow}, and PPO~\citep{schulman2017proximal}: Double DQN and PPO performed comparably, while the Rainbow-style variant performed worse (\appref{sec:rl_algorithms}{Appendix~E}). Our contribution lies in the architectural design and in the representation of MDP instances, not in the optimization algorithm.}
Both stabilize training: experience replay breaks the temporal correlation of experiences, and the target network provides stable target Q-values.%

Our training process follows the standard DQN approach with target network and experience replay. Let $\mathcal{R}$ be the replay buffer containing experiences
$\left\langle \vs^t\!, a^t\!, r^t\!, \vs^{t+1} \right\rangle$
sampled from interactions with the environment.
The Q-network is trained iteratively to minimize the temporal difference error:
\begin{align}
\mathcal{L}(\bm{\theta}) &= \mathbb{E}_{\mathcal{R}} \Big[ \big( Q(\vs^{t}, a^{t}; \bm{\theta}) - y^{t} \big)^2 \Big], \\
y^{t} &= r^{t} + \gamma \cdot \max_{a} Q(\vs^{t+1}, a; \bm{\theta}^-) , \nonumber
\end{align}
where the expectation is over experiences sampled from $\mathcal{R}$, $y^t$ is the target value, and $\bm{\theta}$ and $\bm{\theta}^-$ are the parameters of the network and target network, respectively. After each update, the target network is moved toward the online network, $\bm{\theta}^- \leftarrow \tau \bm{\theta}+(1-\tau)\, \bm{\theta}^-$, with a small $\tau$.

\emph{Graph Convolutional Network.} To address the challenges posed by the large state %
space in our graph-based problem and to ensure transferability, we employ Graph Convolutional Networks (GCNs)~\citep{kipf2017semi}. GCNs allow us to exploit the relational information present in the graph structure, enabling more efficient and effective learning. We use graph convolutional layers to aggregate information from neighboring nodes, capturing the dependencies between nodes in the state representation. To handle edge lengths and directed graphs, our convolutional layers weight each edge by its inverse length and aggregate information separately along incoming and outgoing edges (\cref{sec:architecture}).

\subsection{Decomposition of Action-Value $Q$}
\label{sec:decomposition}

A key challenge in the $k$-server problem is that action-values depend on the entire state $\vs$, suggesting a need for aggregation over all nodes. However, such aggregation is difficult in large graphs.
To address this challenge, we decompose the action-value $Q\left(\vs, a\right)$ into two terms:
\textit{global value $Q^\textit{global}(\vs)$}, which captures the overall value of the entire state, providing %
a global context for the action-value estimation, 
and
\textit{local value $Q^\textit{local}(\vs^\textit{local}_{x_a}, a)$}, which focuses on the specific server chosen by the action $a$ and the state of its neighborhood $\vs^\textit{local}_{x_a}$, capturing local context that determines the advantage of choosing a particular action in a given state.

Our decomposition resembles the Dueling DQN architecture~\citep{wang2016dueling}, which decomposes the action-value $Q(\vs, a)$ into a state-value $V(\vs)$ and an action-advantage $A(\boldsymbol{s}, a)$. 
However, Dueling DQN suffers from two major weaknesses.
First, the action-advantage $A(\boldsymbol{s}, a)$ depends on the complete state $\boldsymbol{s}$, which poses a critical challenge for scalability since the representation of state $\boldsymbol{s}$ grows with the size of the environment.
Second, training the action-advantage function~$A$ requires regularization to avoid a critical identifiability issue, where the advantage function $A$ learns to predict the action-value $Q$ directly, while the state-value function $V$ learns to be ``lazy'' and output values that barely correlate with the actual state values.
In contrast, our local value $Q^\textit{local}(\boldsymbol{s}^\textit{local}_{x_a}, a)$ depends only on the neighborhood of server $a$, so it cannot predict $Q$ on its own, which forces $Q^\textit{global}$ to learn the value of the state; hence, our decomposition requires no such regularization. Only a shift that is equal for all servers remains unidentified, and it changes neither $Q$ nor the chosen action. %
We compare our approach with Dueling DQN in \cref{sec:numerical_results}.
The key benefit of our approach is the ability to train $Q^\textit{global}$ and $Q^\textit{local}$ efficiently on small graphs and then execute trained policies on arbitrarily large graphs (see results for graphs with up to 4096 nodes in \cref{tab:results} and \cref{fig:burnin_fig}). 
This is possible because actions are selected based only on $Q^\textit{local}$, which depends only on the $L$-hop neighborhood of each server and on its distance to the request.
Both terms are essential: without $Q^\textit{global}$, learning is slower and converges to worse policies, and the performance of generalist policies degrades on large graphs (\appref{sec:ablation}{Appendix~C}).
In \cref{sec:locality}, we show, using the exact optimal action-values of small instances, that the choice between servers indeed depends mainly on such local information.

\subsection{Representation of MDP Instance and State}
\label{sec:problem_and_state_representation}

For ease of presentation, we omit the superscript~$t$ from the description of the neural-network architecture for our action-value estimator $Q\left(\vs^{t}, a^{t}\right)$ since all calculations are performed for a given time step $t$. 

For the GCN, we represent the MDP instance and state at time step $t$ as two matrices. First, matrix $\mS \in \sR^{n\times 3}$ is
\begin{equation}
\mS = \left[ \bm{1}_{\{v \,\in\, \vx\}},~ \bm{1}_{\{v \,=\, \sigma\}},~ \vp \right] ,
\end{equation}
where the first column $\bm{1}_{\{v \,\in\, \vx\}}$ is an $n$-element indicator vector for the locations of the servers (i.e., $1$ if there is a server on a node $v \in \gN$, and $0$ otherwise), the second column $\bm{1}_{\{v \,=\, \sigma\}}$ is an $n$-element indicator vector for the location of the request (i.e., $1$ for the node $v$ where the request $\sigma$ is located, and $0$ for all other nodes), and the third column is the vector $\vp$ of request arrival probabilities. %
The above representation encompasses both the state, represented by  $\bm{1}_{\{v \,\in\, \vx\}}$ and $\bm{1}_{\{v \,=\, \sigma\}}$, and certain aspects of the MDP instance, such as $\vp$ (and implicitly the number of servers $k$). 
To complete the specification of the MDP instance,
we also provide a weighted \textit{adjacency matrix} $\mA \in \sR^{n\times n}$, which represents the graph $\gG$ with its edge lengths and directions, as input to our generalist policies: $A_{uv} = 1/\ell_{uv}$ if there is an edge from node $u$ to node $v$, and $A_{uv} = 0$ otherwise. For undirected graphs, $\mA$ is symmetric, and for unit edge lengths, it is the standard adjacency matrix.

To prevent scalability issues arising from the magnitude of arrival probabilities varying with the size of the graph, we translate probabilities $\vp$ to arrival rates $\Lambda = \{\lambda_1, \lambda_2, \ldots, \lambda_n\}$ by multiplying them with the number of nodes $n$: $\lambda_v = p_v \cdot n$. This transformation is necessary %
to avoid the risk of perceiving arrival probabilities in large graphs as disproportionately low. By %
translating arrival probabilities to arrival rates, we ensure scalability. %

\subsection{Q-Network Architecture for Action-Value Decomposition}
\label{sec:architecture}

\paragraph{Shared Backbone}
As shown in \cref{fig:architecture}, we use convolutional layers with residual connections~\citep{kipf2017semi,he2016deep}. Since the graph may be directed, each layer aggregates information separately along outgoing and incoming edges:
\begin{equation}
\mH^{(l+1)} = \operatorname{BN}\Big(\phi\big( \hat{\mA}\, \mH^{(l)} \mW^{(l)}_{\rightarrow} + \hat{\mA}^{\top} \mH^{(l)} \mW^{(l)}_{\leftarrow} + \mH^{(l)} \mW^{(l)}_{\circ} \big)\Big) + \mH^{(l)} ,
\end{equation}
where $\phi$ is a non-linear activation function, which we implement using ReLU in our experiments; $\operatorname{BN}$ is batch normalization; $\mW^{(l)}_{\rightarrow}$, $\mW^{(l)}_{\leftarrow}$, and $\mW^{(l)}_{\circ}$ are matrices of trainable weights for outgoing edges, incoming edges, and the node itself, respectively; and $\hat{\mA} = \mD_\textit{out}^{-\frac{1}{2}} \tilde{\mA}\, \mD_\textit{in}^{-\frac{1}{2}}$ is the normalized adjacency matrix. Here, $\tilde{\mA}$ is the weighted adjacency matrix of the graph $\gG$ with added self-connections (i.e., $\tilde{\mA} = \mA + \mI$, where $\mI$ is the identity matrix), and $\mD_\textit{out}$ and $\mD_\textit{in}$ are the diagonal matrices of the row sums and column sums of $\tilde{\mA}$ (i.e., the weighted out-degrees and in-degrees of the nodes). For undirected graphs, $\hat{\mA}^{\top} = \hat{\mA}$, and the layer reduces to a standard graph convolution~\citep{kipf2017semi}.
The input to the first convolutional layer is the state representation $\mH^{(0)} = \mS \mW^{\textit{init}}$, where $\mW^{\textit{init}}$ represents an initial linear mapping applied to $\mS$. This linear mapping is introduced to enable the model to extract relevant features from the input before feeding it into the convolutional layers.

\paragraph{Global Value}
There are $L$ such convolutional layers.
The output $\mH^{(L)}$ of the last convolutional layer is first used for estimating the global value $Q^\textit{global}(\vs)$:
\begin{equation}
Q^\textit{global}(\vs) = \vw^{\textit{global}\top} \operatorname{AvgPool}\big(\mH^{(L)}\big) + b^{\textit{global}} ,
\end{equation}
where $\vw^{\textit{global}}$ and $b^{\textit{global}}$ are trainable weights.

\paragraph{Local Value}
Second, we use the output $\mH^{(L)}$ of the last convolutional layer to estimate a local value $Q^\textit{local}(\vs^\textit{local}_{x_a}, a)$ for each server $a \in \{1, \ldots, k\}$:
\begin{equation}
Q^\textit{local}(\vs^\textit{local}_{x_a}, a) = \operatorname{MLP}^{\textit{local}}\big(\emH^{(L)}_{x_a}, \, d(x_a, \sigma) \big) ,
\end{equation}
where $\emH^{(L)}_{x_a}$ is row $x_a$ of $\mH^{(L)}$, $d(x_a, \sigma)$ is the distance from node $x_a$ to the request $\sigma$, and $\operatorname{MLP}^{\textit{local}}$ is a sequence of fully-connected feed-forward layers with non-linear activation.
Note that $\emH^{(L)}_{x_a}$ depends only on the $L$-hop neighborhood of $x_a$; hence, $\vs^\textit{local}_{x_a}$ is the subgraph spanned by nodes within $L$ hops of $x_a$.

\paragraph{Action-Value Estimation}
Finally, we calculate the action-value of sending server $a$  from node $x_a$ as
\begin{equation}
    Q(\vs, a) = Q^\textit{global}(\vs) + Q^\textit{local}(\vs^\textit{local}_{x_a}, a) .
\end{equation}

Note that we can find the optimal action to take in state $\vs$ based only on local values:
\begin{align}
a^* &= \argmax_a Q^\textit{global}(\vs) + Q^\textit{local}(\vs^\textit{local}_{x_a}, a)
= \argmax_a Q^\textit{local}(\vs^\textit{local}_{x_a}, a) . \label{eq:argmax}
\end{align}

This is crucial for scalability: once a policy is trained, the action-value estimator $Q^\textit{local}(\vs^\textit{local}_{x_a}, a)$ can be evaluated on small subgraphs $\vs^\textit{local}_{x_a}$ to find an optimal action.

\paragraph{Training Process} 
To ensure transferability, we train the generalist policy over a set of randomly generated MDP instances. This set includes instances drawn from a distribution $\mathcal{D}$ that spans diverse graph topologies (including directed graphs), edge lengths, server counts, and request arrival distributions. 
This approach ensures that the learned policy is transferable, i.e., it performs well on new MDP instances, including instances with larger graphs than those drawn from $\mathcal{D}$.

%% file: figures/architecture.tex
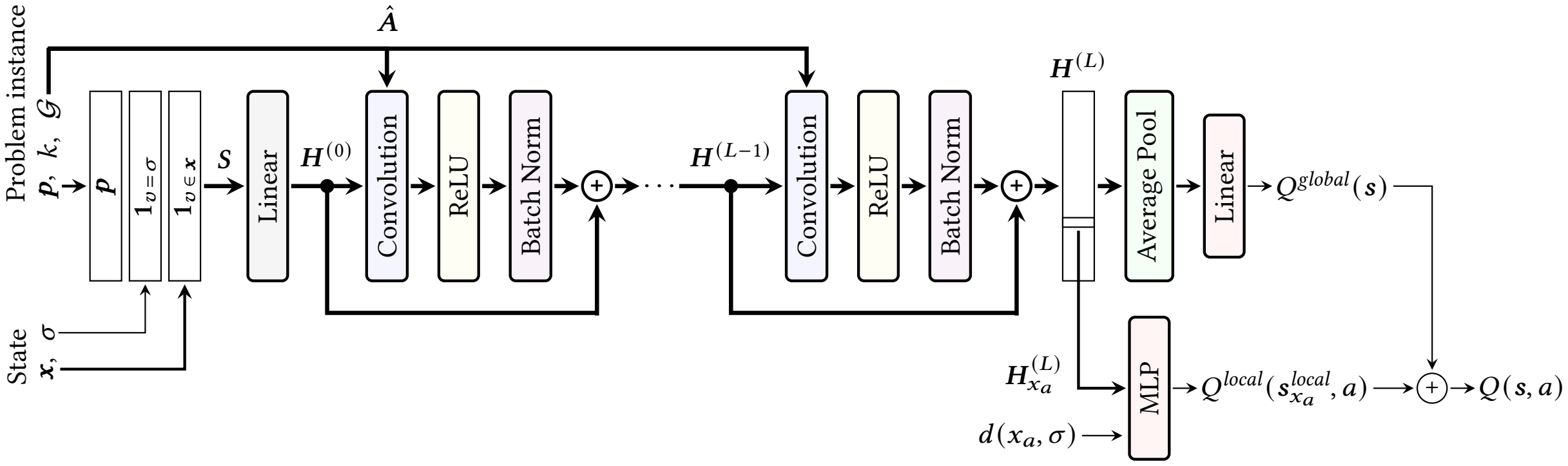
\begin{figure*}
\centering
\resizebox{0.9\textwidth}{!}{%
\begin{tikzpicture}[
  inner sep=0pt, 
  outer sep=0pt,
  font=\small,
  data_flow/.style={->, -stealth, shorten >= 1pt, shorten <= 1pt},
  data_flow_scalar/.style={data_flow},
  data_flow_vector/.style={data_flow, thick},
  data_flow_matrix/.style={data_flow, very thick},
  data_processing/.style={draw, inner sep=3pt, minimum height=6em, rounded corners=1.6pt, thick},
]

\node[] (input_x) {\rotatebox{90}{$\vx$,}};
\node[above=0.5em of input_x] (input_sigma) {\rotatebox{90}{$\sigma$}};
\node [above=4em of input_sigma] (input_p) {\rotatebox{90}{$\vp$,}};
\node[above=0.5em of input_p] (input_k) {\rotatebox{90}{$k$,}};
\node[above=0.5em of input_k] (input_G) {\rotatebox{90}{$\gG$}};

\node[left=0.75em of input_x, anchor=south, yshift=-0.5em] {\rotatebox{90}{State}};
\node[left=0.75em of input_p, anchor=south, yshift=-0.5em] {\rotatebox{90}{Problem instance}};

\node[draw, inner sep=1pt, right=1em of input_p, minimum width=1em, minimum height=6em, fill=white] (repr_p) {\rotatebox{90}{$\vp$}};
\node[draw, inner sep=1pt, right=0.25em of repr_p, minimum width=1em, minimum height=6em, fill=white] (repr_sigma) {\rotatebox{90}{$\bm{1}_{v \,=\, \sigma}$}};
\node[draw, inner sep=1pt, right=0.25em of repr_sigma, minimum width=1em, minimum height=6em, fill=white] (repr_x) {\rotatebox{90}{$\bm{1}_{v \,\in\, \vx}$}};

\draw [data_flow_vector] (input_p) -- (repr_p);

\draw [data_flow_scalar] (input_sigma) -| (repr_sigma);
\draw [data_flow_vector] (input_x) -| (repr_x);

\node[data_processing, right=1.5em of repr_x, fill=gray!8] (lin_init) {\rotatebox{90}{Linear}};
\draw [data_flow_matrix] (repr_x) -- node [above=5pt] {$\mS$} (lin_init);

\node[data_processing, right=2.5em of lin_init, fill=blue!4] (conv1) {\rotatebox{90}{Convolution}};
\draw [data_flow_matrix] (lin_init) -- node (H0) {} (conv1);
\node [circle, fill, minimum width=4pt] at (H0) {};
\node [above=5pt of H0] {$\mH^{(0)}$};
\node [above=1.5em of input_G] (input_G_above) {};
\draw [data_flow_matrix, shorten >=-0.75pt, -] (input_G) -- (input_G_above);
\draw [data_flow_matrix, shorten <=-0.75pt] (input_G_above) -| node [above=5pt] {$\hat{\mA}$} (conv1);

\node[data_processing, right=1em of conv1, fill=yellow!5] (relu1) {\rotatebox{90}{ReLU}};
\draw [data_flow_matrix] (conv1) -- (relu1);

\node[data_processing, right=1em of relu1, fill=violet!5] (bn1) {\rotatebox{90}{Batch Norm}};
\draw [data_flow_matrix] (relu1) -- (bn1);

\node[draw, circle, inner sep=1pt, right=1em of bn1, thick] (skip1) {\textbf{+}};
\draw [data_flow_matrix] (bn1) -- (skip1);

\node [below=3.5em of skip1] (skip1_below) {};
\draw [data_flow_matrix, shorten >=-0.75pt, -] (H0) |- (skip1_below);
\draw [data_flow_matrix, shorten <=-0.75pt] (skip1_below) -| (skip1);

\node [right=1em of skip1] (conv_middle) {${\dots}$};
\draw [data_flow_matrix] (skip1) -- (conv_middle);

\node[data_processing, right=3.5em of conv_middle, fill=blue!4] (convL) {\rotatebox{90}{Convolution}};
\draw [data_flow_matrix] (conv_middle) -- node (HLmin1) {} (convL);
\node [circle, fill, minimum width=4pt] at (HLmin1) {};
\node [above=5pt of HLmin1] {$\mH^{(L-1)}$};
\draw [data_flow_matrix, shorten <=-0.75pt] (input_G_above) -| (convL);

\node[data_processing, right=1em of convL, fill=yellow!5] (reluL) {\rotatebox{90}{ReLU}};
\draw [data_flow_matrix] (convL) -- (reluL);

\node[data_processing, right=1em of reluL, fill=violet!5] (bnL) {\rotatebox{90}{Batch Norm}};
\draw [data_flow_matrix] (reluL) -- (bnL);

\node[draw, circle, inner sep=1pt, right=1em of bnL, thick] (skipL) {\textbf{+}};
\draw [data_flow_matrix] (bnL) -- (skipL);

\node [below=3.5em of skipL] (skipL_below) {};
\draw [data_flow_matrix, shorten >=-0.75pt, -] (HLmin1) |- (skipL_below);
\draw [data_flow_matrix, shorten <=-0.75pt] (skipL_below) -| (skipL);

\node[draw, inner sep=1pt, right=1em of skipL, minimum width=1em, minimum height=6em, fill=white] (HL) {};
\draw [data_flow_matrix] (skipL) -- (HL);
\node [above=4pt of HL] {$\mH^{(L)}$};

\node[data_processing, right=1em of HL, fill=green!4] (avg_pool) {\rotatebox{90}{Average Pool}};
\draw [data_flow_matrix] (HL) -- (avg_pool);

\node[data_processing, right=1em of avg_pool, minimum height=4.5em, fill=red!4] (lin_global) {\rotatebox{90}{Linear}};
\draw [data_flow_vector] (avg_pool) -- (lin_global);

\node[right=1em of lin_global] (global_value) {$Q^\textit{global}(\vs)$};
\draw [data_flow_scalar] (lin_global) -- (global_value);

\node [below=-2em of HL, draw, minimum width=1em, minimum height=0.3em] (local_slice) {};

\node[data_processing, below=1.15em of avg_pool, minimum height=4.5em, fill=red!4] (MLP_local) {\rotatebox{90}{MLP}};
\draw [data_flow_vector] (local_slice) |- node [left, xshift=-4pt, yshift=4pt] {$\mH^{(L)}_{x_a}$} (MLP_local);

\node[right=1em of MLP_local] (advantage_value) {$Q^\textit{local}(\vs^\textit{local}_{x_a}, a)$};
\draw [data_flow_scalar] (MLP_local) -- (advantage_value);

\node[left=0em of MLP_local, yshift=-1.5em] (dist_anchor) {};
\node[left=1.5em of dist_anchor] (dist) {$d(x_a, \sigma)$};
\draw [data_flow_scalar] (dist) -- (dist_anchor);

\node[draw, circle, inner sep=1pt, right=1.5em of advantage_value] (combination) {{+}};
\draw [data_flow_scalar] (advantage_value) -- (combination);
\draw [data_flow_scalar] (global_value) -| (combination);

\node[right=1em of combination] (Q_value) {$Q(\vs, a)$};
\draw [data_flow_scalar] (combination) -- (Q_value);
\end{tikzpicture}}
\caption{Architecture of our action-value estimator. Note the decomposition of action-value $Q(\vs, a)$ into $Q^\textit{global}$, which depends on the entire state but not the action, and into $Q^\textit{local}$, which depends on both the state and the action but only on a local neighborhood around node $x_a$. Each convolution aggregates information along the outgoing and incoming edges of the graph, using the normalized adjacency matrix $\hat{\mA}$, which captures edge lengths and directions.
Thick, semi-thick, and thin lines represent matrices, vectors, and scalars, respectively.}
\label{fig:architecture}
\end{figure*}

%% file: numerical.tex
\section{Numerical Evaluation}
\label{sec:numerical}

\subsection{Baseline Policies}
\label{sec:baselines}

We compare our approach to several baselines, including heuristics (greedy policy), prior RL approach (MLP DQN), a policy trained on a single MDP instance (GCN DQN), state-of-the-art online algorithm (WFA), and other competitive online algorithms (Harmonic and Balance).
We provide a more detailed description of these baselines in \appref{sec:detailed_baselines}{Appendix~F}. 

\emph{Greedy Policy}:
The Greedy policy simply selects the nearest server at each time \(t\), choosing \(a\) that minimizes the distance from the location of server \(a\) at time~$t$ to the current request location \(\sigma^t\), i.e., \(\pi_{\text{greedy}}(\vs^t) = {\arg\min}_{a \in \gA} \, d(x_a^t, \sigma^t)\), breaking ties uniformly at random. Despite its simplicity, it has historically demonstrated excellent performance~\citep{bertsimas2019k}.

\emph{MLP DQN}:
We also consider deep Q-learning with a fully connected feed-forward network as a baseline (MLP DQN).
Note that MLP DQN is a stronger baseline than the approach proposed by \citet{lins2019deep}.
Please see \appref{sec:detailed_baselines}{Appendix~F} for a summary of the differences and for numerical results demonstrating that MLP DQN performs better than the approach of \citet{lins2019deep}.
However, while MLP DQN is effective compared to prior approaches, it faces significant challenges in terms of scalability and transferability, which motivates our generalist GCN DQN approach.

\emph{GCN DQN}:
To isolate the benefit of training a generalist policy, we also train a policy with a graph-convolutional network on each individual MDP instance and evaluate it on the same instance.

\emph{WFA}: Work Function Algorithm (WFA) is an online approach that builds on network flow optimization~\citep{Borodin1998OnlineCA}. WFA is one of the most well-established algorithmic approaches for solving the $k$-server problem, balancing theoretical competitiveness and practical performance~\citep{Rudec}. WFA computes a decision based on historical data.
To make a fair comparison with this approach, we provide a sequence of requests as \textit{burn-in} for WFA, thereby enabling it to learn the request arrival distribution. 
We also conduct experiments in which the other approaches, like WFA, do not observe the actual arrival rates but rather arrival rates estimated from prior requests. Due to lack of space, we present these results in \appref{sec:numerical_unknown_arrival}{Appendix~J}; we did not observe any significant advantage or disadvantage from using the estimated arrival rates.

\emph{Harmonic}:
The online Harmonic policy, which selects each server with probability inversely proportional to its distance from the request, achieves \(O(2^k \log k)\)-competitiveness~\citep{10.1145/331605.331606}.

\emph{Balance}:
Finally, the Balance policy, which dispatches the server that minimizes its cumulative distance traveled, including the distance to the current request, is $k$-competitive on metric spaces with $k+1$ points~\citep{manasse1990competitive}.

\subsection{MDP Instances}
\label{sec:problem_instances}

\paragraph{Graphs}
We conduct experiments on three classes of random graphs and two real-world graphs.

\emph{Random Grids}: We employ the GRE method introduced by 
\citet{peng2012random,peng2014random}
to generate two-dimensional grids that resemble real-world road networks.
First, we create an $m \times m$ grid of nodes and edges ($n = m \cdot m$). Then, horizontal and vertical edges are randomly removed with different probabilities,
and diagonal edges are randomly added.
By using probabilities from \citet{peng2014random}, we generate graphs that resemble real-world road networks in terms of their topology; we refer the reader to \citet{peng2014random} for details.

\emph{Random Trees}: We generate random trees through an iterative process of adding nodes one-by-one. For each node~$u$ (excluding the first), a parent node $v$ is chosen uniformly at random from the set of previously added nodes:
$v \sim \text{Uniform}\{1, 2, \ldots, u-1\}$.
An edge is then added between the selected parent $v$ and the current node $u$, creating a random tree iteratively.

\emph{Random Directed Grids}: To model one-way streets, we create an $m \times m$ grid and assign each edge a direction uniformly at random. If the resulting graph is not strongly connected, we repeatedly add the reverse of an edge between strongly connected components until every node can be reached from every other node.

\emph{Edge Lengths}: For each class, we consider both unit edge lengths and random edge lengths, which we draw independently for each edge from an exponential distribution with mean $1$; in directed grids, the two directions of a two-way edge receive different lengths.

\emph{Real-World Networks}: The Sioux Falls (SF) and the Eastern Massachusetts (EM) graphs represent real-world transportation networks with 24 and 74 nodes, respectively. The nodes represent intersections, while edges represent road segments between intersections~\citep{Bstabler}. We use their real free-flow travel times as edge lengths (normalized by their mean); since travel times in EM differ by direction, we treat EM as a directed graph and SF as an undirected graph. We also evaluate on the topologies of these networks with unit edge lengths.

\emph{Graph Sizes.} We train generalist policies on graphs with $n = 25$, $49$, and $81$ nodes. We evaluate them on graphs with $n = 16$, $25$, $49$, and $81$ nodes, and, without retraining, on graphs with $n = 1024$, $2025$, and $4096$ nodes.

\emph{Number of Servers and Arrival Rates.} 
Unless stated otherwise, we set the number of servers to $k = n/6$, rounded to the nearest integer. To evaluate transferability with respect to the number of servers, we also conduct experiments with fewer servers ($k = n/12$) and more servers ($k = n/3$), which we present in \appref{sec:server_counts}{Appendix~I}.
To generate request arrival probabilities $\vp$, 
we draw random weights 
$\evw_1, \evw_2, \ldots, \evw_n$ 
from an exponential distribution, and then
normalize these weights: 
$\evp_i = \evw_i / \sum_{j=1}^{n} \evw_j$.
For each graph class, edge-length setting, and graph size, we generate 5 random graphs, each with different request arrival probabilities generated at random.

\subsection{Experimental Setup}
\label{sec:experimental_setup}

\emph{Model Training.}
For each specific MDP instance, we train an MLP DQN policy and a specialist policy (GCN DQN).
For MLP DQN, the training duration has to scale with the size of the graph to ensure convergence: we train MLP DQN for 200,000 steps on the smallest graphs (16 nodes), increasing the number of steps by 40\% for each subsequent graph size.
Our specialist policy, on the other hand, converges in only 120,000 steps on all graph sizes.
In contrast, we train a \emph{single} generalist policy (Generalist GCN DQN), which we apply to every MDP instance in our experiments, regardless of the graph class, topology, size, edge lengths, number of servers, or arrival probabilities.
To demonstrate transferability between instances, we \textit{train Generalist GCN DQN on a set of MDP instances that are separate from the evaluation instances}:
during training, we maintain a population of 50 random graphs for each of the sizes $n = 25$, $49$, and $81$, drawn from all three graph classes, with unit and random edge lengths, each with random arrival probabilities and $k = n/6$ servers, and we replace this population with newly generated graphs every 30 training iterations.
The training of Generalist GCN DQN converges in 600,000 steps. In particular, the generalist policy is never trained on the SF and EM networks, on graphs with more than 81 nodes, or on instances with $k \neq n/6$; all results on these instances are obtained without retraining.

\emph{Evaluation.} 
For evaluation, we generate 25 episodes for each MDP instance, each containing 4000 requests. We use the first 100 requests for burn-in (see description of WFA above), and evaluate each approach on the remaining 3900 requests. We measure performance as the relative episodic cost compared to an optimal offline solution, and we report the mean and standard deviation over all episodes of all graphs of a given class and size.
To test the scalability of Generalist GCN DQN, we conduct experiments on 5 random graphs of each class with 1024, 2025, and 4096 nodes (25 episodes each).  
Due to computational challenges, training GCN DQN, MLP DQN, and testing WFA (see inference times) on these large graphs is infeasible. Hence, we use Greedy, Harmonic, and Balance as baselines for scalability.
On small instances, we also compare our generalist policy to the optimal online policy, which we compute exactly (\cref{sec:locality}).

\emph{Hyper-Parameter Search.}
The key hyperparameters of Generalist GCN DQN are the number of graph-convolutional layers and the number of hidden channels. We use $L = 10$ graph-convolutional layers with 128 channels, where the eight inner layers share their weights in consecutive pairs; $\operatorname{MLP}^{\textit{local}}$ has 6 hidden layers with 32 units each.
We train with the Adam optimizer (learning rate $10^{-3}$), a batch of 512 parallel environments for each graph size, a replay buffer of 10,000 experiences per graph size, 4 gradient updates per environment step, discount factor $\gamma = 0.99$, and soft target-network updates with $\tau = 0.005$. We use $\epsilon$-greedy exploration with $\epsilon = 0.5$ for the first 60\% of training and $\epsilon = 0.1$ afterwards. Every 10,000 steps, we evaluate the policy on a fixed set of validation instances, and we keep the best checkpoint.
In the case of MLP DQN, we scale the number of parameters with the size of the graph, maintaining parity with benchmarks and tuning the temporal discount factor and learning rate.
WFA relies on a look-back window for past requests, with larger windows potentially leading to better performance. However, computational costs rise significantly for larger windows. Our maximum affordable window size for WFA is 100 requests, resulting in approximately 9 minutes of WFA runtime for a single episode on the EM graph. Meanwhile, training our generalist policy, which is then applied to all MDP instances, takes approximately 3 hours on a single GPU.

\emph{Hardware and Software.} 
We performed all experiments on a computer with two AMD EPYC 7763 64-core CPUs, 1 TiB RAM, and two NVIDIA RTX A5000 GPUs. We trained the generalist policy and evaluated it on the largest graphs using a GPU; all other training and evaluation was performed on the CPUs.
We implemented all neural networks using PyTorch.
We implemented WFA following the most common approach, casting it as a network flow problem~\citep{bertsimas2019k}.
We solve this problem, as well as the network flow problem for the optimal offline solution, using the minimum-cost flow solver of Google OR-Tools.

\emph{Inference Times.}
To compare the inference times of different approaches, we evaluated all of them on the real-world EM graph (74 nodes), using a single CPU thread and making one decision at a time. For 10 episodes of 4,000 steps (40,000 steps in total),
our generalist policy took 216.8 seconds, GCN DQN took 311.8 seconds, MLP DQN took 13.8 seconds, Greedy took 6.7 seconds, Balance took 11.1 seconds, and Harmonic took 51.0 seconds. All of these are below 0.01 seconds per decision, which is negligible for most practical applications, whereas WFA took approximately 1.1 hours.

\emph{Number of Parameters.}
The number of parameters in the MLP DQN architecture grows with the graph size as the dimensionality of its input depends on the number of nodes~$n$.
For example, it has 46,480 parameters for $n = 16$, over 1.1 million for $n = 81$, and would have more than 3 billion for $n = 4096$.
In contrast, our architecture has a constant number of parameters, 308,354 in our experiments, regardless of the graph size.

\input{tables/burn_in_table}
\input{figures/burn_in_plot}
\input{figures/dist_shift}

\subsection{Numerical Results}
\label{sec:numerical_results}

\paragraph{Comparison of Policies} 
As shown by \cref{fig:burnin_fig} and \cref{tab:results},\footnote{\cref{tab:results} shows one trained policy per method; for 10 generalist policies trained with other seeds and validated on graphs separate from all test graphs, the mean cost is within 0.03 of \cref{tab:results} (\appref{sec:runs}{Appendix~G}).} %
Harmonic and Balance consistently underperform, and WFA performs similarly to Greedy. MLP DQN performs well on small graphs, but its performance deteriorates significantly with increasing graph size. GCN DQN, which is trained specifically for each MDP instance, performs best on some of the smallest graphs. Notably, our generalist policy, which is a single policy for all graph classes and is applied to these instances without retraining, performs close to the instance-specific policies on small graphs and outperforms all baselines on all graphs with 81 or more nodes and matches the best baseline on the EM network, %
even though it was trained only on graphs with at most 81 nodes and never on EM or SF. %
We observe the same trends on random trees and on graphs with unit edge lengths (\appref{sec:additional_results}{Appendix~H}).
Our generalist policy also outperforms Dueling DQN~\citep{wang2016dueling} with the same graph-convolution backbone, training, and computational budget: both perform similarly on graphs of the training sizes, but under transfer to larger graphs, new road networks, and other numbers of servers, our cost is lower in 26 of 29 settings, and our policy converges faster (\appref{sec:dueling}{Appendix~D}). %

\emph{Zero-Shot Robustness to Distribution Shift in Arrival Rates.} 
\cref{fig:dist_shift} demonstrates that our proposed generalist policy is robust to significant changes in the distribution of arrival rates: our policy, which was trained on MDP instances with arrival rates drawn from an exponential distribution, performs well on MDP instances with arrival rates drawn from lognormal, Poisson, and binomial distributions, matching the performance of generalist policies that were trained with these specific distributions.

\subsection{Analysis of the Global-Local Decomposition}
\label{sec:locality}

\begin{figure}[!t]
\centering
\includegraphics[width=\columnwidth]{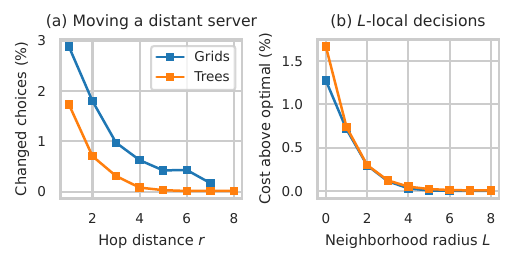}
\caption{Exact analysis on 60 small instances. (a)~Fraction of cases in which moving a third server at hop distance $r$ by one hop changes which of two servers is better. (b)~Cost of selecting servers based only on their $L$-hop neighborhoods, relative to the optimal online policy.}
\label{fig:locality}
\end{figure}

Our policy selects servers based only on $Q^\textit{local}$, which observes the $L$-hop neighborhood of each server and its distance to the request, even though the optimal action-values depend on the entire state. To examine why this suffices, we computed the optimal action-values $Q^*$ and the optimal online policy exactly, by value iteration, on 60 small instances (random grids and trees with unit edge lengths, $16 \leq n \leq 49$, $2 \leq k \leq 5$; details and 125 weighted and directed instances in \textbf{\appref{sec:locality_details}{Appendix~B}}). %
First, distant servers barely affect the choice between two servers $a$ and $b$: when a third server is moved by one hop, $Q^*(\vs, a)$ changes regardless of that server's distance, which is the global context captured by $Q^\textit{global}$, but the better of $a$ and $b$ changes in less than 1\% of the cases once the moved server is at least 3 hops away (\cref{fig:locality}(a)). Second, local information suffices for near-optimal decisions: a policy that selects servers based only on their $L$-hop neighborhoods, using the decomposition imposed by our architecture, is on average within 0.1\% of the optimal online policy for $L \geq 3$ (\cref{fig:locality}(b)), while Greedy is 6.4\% (grids) and 9.3\% (trees) worse than optimal on these instances. Our generalist policy, whose local term observes $L = 10$ hops, is on average within 1.7\% (grids) and 2.5\% (trees) of the optimal online policy.

\emph{Ablation Study.} Although the choice between servers is local, the action-values themselves are not, and $Q^\textit{global}$ is essential for learning them. In an ablation study in which we remove $Q^\textit{global}$ from our architecture, learning is slower and converges to worse policies in all 96 runs on individual instances, and generalist policies degrade most on large graphs (see \textbf{\appref{sec:ablation}{Appendix~C}}).

%% file: tables/burn_in_table.tex
\begin{table*}[t]
\centering
\caption{Episodic travel cost relative to the optimal offline solution (lower is better) on road networks with real travel times (EM, SF) and on random grids with random edge lengths. Our generalist policy is a single policy for all graph classes; graphs with more than 81 nodes, EM, and SF are not seen during training.}
\label{tab:results}
\footnotesize
\setlength{\tabcolsep}{3.5pt}
\resizebox{\textwidth}{!}{%
\begin{tabular}{lrlllllll}
\toprule
{Type} & {Size $n$} & {Harmonic} & {Balance} & {Greedy} & {WFA} & {MLP DQN} & {GCN DQN} & {Generalist GCN DQN} \\
\midrule
EM & 74 & 3.509 ± 0.048 & 1.912 ± 0.031 & 1.343 ± 0.016 & 1.374 ± 0.018 & 1.370 ± 0.019 & 1.232 ± 0.015 & \textbf{1.224 ± 0.013} \\
\hline
SF & 24 & 2.062 ± 0.024 & 1.554 ± 0.023 & 1.200 ± 0.013 & 1.254 ± 0.009 & 1.201 ± 0.011 & \textbf{1.171 ± 0.011} & 1.176 ± 0.010 \\
\hline
\multirow[c]{7}{*}{\rotatebox{90}{Directed Grid}}
 & 16 & 1.941 ± 0.173 & 1.493 ± 0.060 & 1.363 ± 0.145 & 1.380 ± 0.081 & \textbf{1.166 ± 0.032} & 1.171 ± 0.027 & 1.195 ± 0.016 \\
 & 25 & 2.051 ± 0.124 & 1.543 ± 0.044 & 1.458 ± 0.192 & 1.448 ± 0.145 & 1.262 ± 0.024 & \textbf{1.256 ± 0.019} & 1.285 ± 0.055 \\
 & 49 & 2.862 ± 0.154 & 1.652 ± 0.033 & 1.583 ± 0.115 & 1.572 ± 0.061 & 1.395 ± 0.030 & 1.354 ± 0.054 & \textbf{1.332 ± 0.066} \\
 & 81 & 3.907 ± 0.247 & 1.786 ± 0.046 & 2.340 ± 0.480 & 2.116 ± 0.458 & 1.820 ± 0.218 & 1.862 ± 0.297 & \textbf{1.642 ± 0.245} \\
 & 1024 & 10.839 ± 0.405 & 1.813 ± 0.038 & 1.904 ± 0.071 & - & - & - & \textbf{1.460 ± 0.044} \\
 & 2025 & 14.205 ± 0.494 & 1.788 ± 0.040 & 1.746 ± 0.055 & - & - & - & \textbf{1.405 ± 0.035} \\
 & 4096 & 18.223 ± 0.598 & 1.693 ± 0.030 & 1.538 ± 0.034 & - & - & - & \textbf{1.314 ± 0.023} \\
\hline
\multirow[c]{7}{*}{\rotatebox{90}{Grid (GRE)}}
 & 16 & 1.919 ± 0.168 & 1.577 ± 0.052 & 1.262 ± 0.080 & 1.292 ± 0.077 & \textbf{1.163 ± 0.063} & 1.169 ± 0.067 & 1.190 ± 0.078 \\
 & 25 & 2.161 ± 0.099 & 1.662 ± 0.059 & 1.353 ± 0.095 & 1.359 ± 0.039 & 1.273 ± 0.040 & \textbf{1.255 ± 0.046} & 1.268 ± 0.035 \\
 & 49 & 3.130 ± 0.193 & 1.885 ± 0.058 & 1.360 ± 0.087 & 1.374 ± 0.033 & 1.372 ± 0.039 & \textbf{1.229 ± 0.027} & 1.254 ± 0.022 \\
 & 81 & 3.805 ± 0.250 & 1.944 ± 0.038 & 1.417 ± 0.072 & 1.454 ± 0.059 & 1.636 ± 0.084 & 1.328 ± 0.052 & \textbf{1.319 ± 0.047} \\
 & 1024 & 11.542 ± 0.312 & 1.963 ± 0.040 & 1.428 ± 0.030 & - & - & - & \textbf{1.328 ± 0.025} \\
 & 2025 & 14.629 ± 0.568 & 1.855 ± 0.034 & 1.367 ± 0.022 & - & - & - & \textbf{1.313 ± 0.030} \\
 & 4096 & 18.689 ± 0.567 & 1.678 ± 0.026 & 1.288 ± 0.014 & - & - & - & \textbf{1.251 ± 0.017} \\
\bottomrule
\end{tabular}%
}
\end{table*}

%% file: figures/burn_in_plot.tex
\begin{figure*}[t]
\centering
\includegraphics[width=\textwidth]{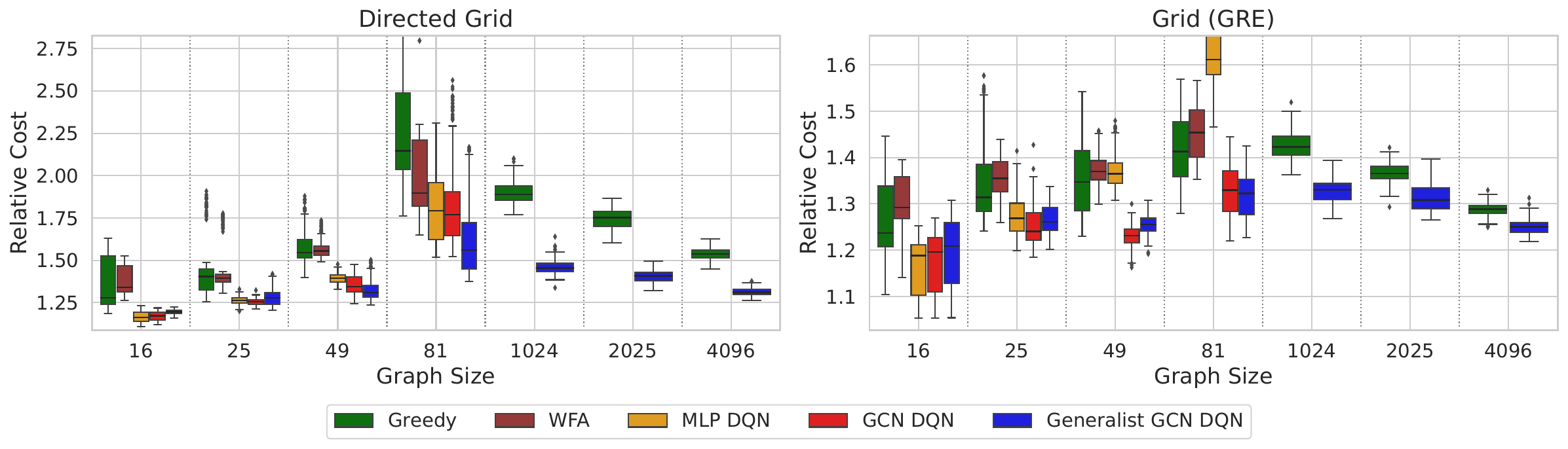}
\caption{Episodic travel cost with various policies on random directed grids and random grids with random edge lengths, expressed relative to the offline episodic cost (lower is better). Graphs with more than 81 nodes are not seen during training.}
\label{fig:burnin_fig}
\end{figure*}

%% file: figures/dist_shift.tex
\begin{figure*}[t]
\centering
\includegraphics[width=\textwidth]{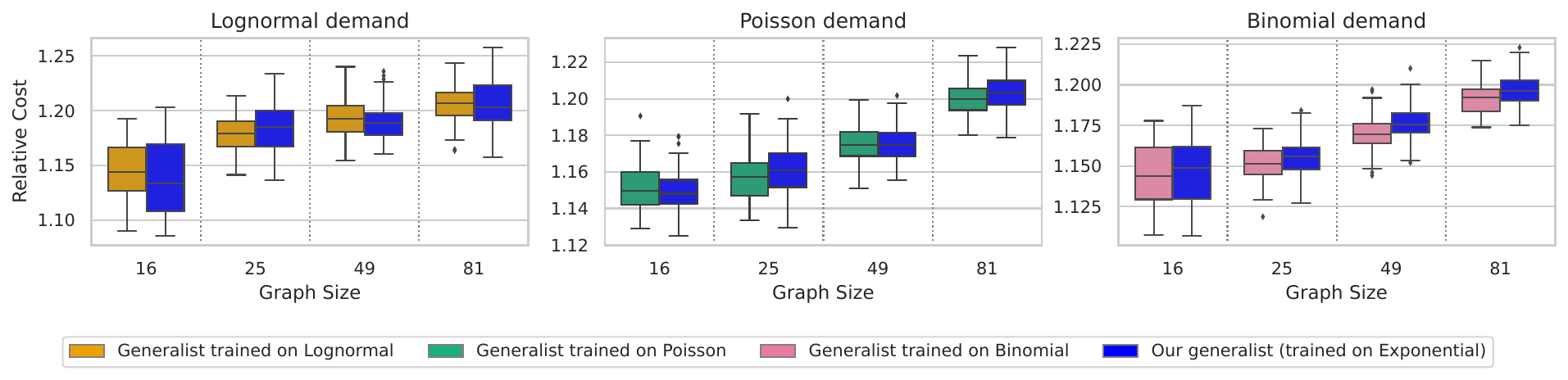}
\caption{Robustness to distribution shifts on random grids with unit edge lengths. Our generalist policy (blue), trained only with exponentially distributed arrival rates, is evaluated with lognormal, Poisson, and binomial arrival rates and compared to generalist policies trained on these distributions. Costs are relative to the offline cost (lower is better); results on random trees are similar (\appref{fig:dist_shift_tree}{Figure~11}).}
\label{fig:dist_shift}
\end{figure*}

%% file: related.tex
\section{Related Work}
\label{sec:related}

The $k$-server problem has been extensively studied, %
and providing a comprehensive summary of prior work is beyond the scope of this paper. We refer readers to the surveys of this domain by  \citet{bertsimas2019k} and \citet{koutsoupias2009k}. %
The $k$-server problem was first introduced by \citet{manasse1988competitive,manasse1990competitive}. Around the same time, \citet{sleator1985amortized} introduced competitive analysis, a principled paradigm for evaluating online algorithms. %
The problem has remained a popular choice among computer scientists over the last three decades as it presents a rather simple setting that serves as an abstraction for many practical problems (e.g., emergency resource allocation and caching~\citep{bertsimas2019k}) while presenting several algorithmic challenges. Much of the prior work has focused on designing online algorithms, evaluating their competitive ratios, and generalizing the competitive ratios of online algorithms~\citep{chrobak1991new,chrobak1991optimal,grove1991harmonic}. Learning-based approaches to combinatorial optimization on graphs~\citep{khalil2017learning,kool2019attention} address static problems in which the complete instance is known in advance. 
In contrast, the $k$-server problem is online, and our action-dependent term uses only local information, while the action-values of \citet{khalil2017learning} depend on a pooled embedding of the entire graph. %
RL has also been applied to related online problems, such as dynamic vehicle routing~\cite{joe2020deep,sivagnanam2026dynamic}, ride-pooling~\cite{shah2020neural}, and responder stationing~\cite{sivagnanam2024multi}. These approaches train policies for a specific service area, whereas our generalist policy can be applied to any graph without retraining.
We present a more detailed review of related work on the $k$-server problem in \appref{sec:ext_rel_work}{Appendix~A}.

%% file: concl.tex
\section{Conclusion}
\label{sec:concl}

Despite the fundamental nature and significance of the $k$-server problem, there is extremely limited prior work on solving this problem using RL, even though learning has obvious advantages. %
We hypothesize that this gap is due to the difficulty of handling the large and combinatorial state space. %
We addressed this gap by introducing a novel decomposition of action-values into global and local values, estimated using a shared graph convolutional backbone.
Not only did our approach scale to larger graphs than any prior learning-based approach, but we also demonstrated that our generalist policies can be zero-shot transferred to new graph instances without further training. 

\emph{Limitations.} In this paper,
we focused on a fundamental formulation of the online $k$-server problem, demonstrating scalability and transferability.
While we believe that our approach is applicable to specific practical problems (e.g., emergency-response dispatch), this remains to be confirmed in simulation-based experiments.

%% file: appendix.tex
\input{tables/symbols}

The appendix is organized by topic. \Cref{sec:ext_rel_work} extends the discussion of related work. \Cref{sec:locality_details,sec:ablation,sec:dueling,sec:rl_algorithms} analyze our architecture: the exact analysis of the global-local decomposition, an ablation study of $Q^\textit{global}$, a comparison with Dueling DQN, and a comparison of reinforcement learning algorithms. \Cref{sec:detailed_baselines,sec:runs,sec:additional_results,sec:server_counts,sec:numerical_unknown_arrival} describe the baselines in detail and present additional experiments: variation across training runs, results on further graph classes, different numbers of servers, and estimated arrival probabilities.

\section{Extended Discussion of Related Work}
\label{sec:ext_rel_work}

\paragraph{$k$-server Problem}
There are two major versions of the $k$-server problem: the offline version, in which the set of requests to be served is known beforehand, and the online version, in which the requests arrive as decisions are made. The offline problem can be reduced to the standard network flow optimization problem and solved efficiently~\citep{chrobak1991new,bertsimas2019k}. The reduction is based on the addition of a source and a sink to the existing graph, along with an additional node for each of the requests, manipulating the weights of the edges to direct the flow between the source and the sink, and solving a minimum-cost maximum-flow problem on the modified graph~\citep{chrobak1991new}.
The offline solution can then be used for competitive analysis of the online problem, where the requests are not known in advance. Many online approaches have been proposed for solving the $k$-server problem, and despite the complexity of the problem, several simple algorithms work reasonably well. For example, a simple greedy algorithm is a deterministic approach that always dispatches the server that is closest to a request for service. Despite being non-competitive, such an approach has been noted to work well in several settings~\citep{bertsimas2019k}. Besides deterministic approaches, there are several randomized algorithms that work well; e.g., Harmonic is a competitive algorithm that selects servers with probability inversely proportional to the distance from the request~\citep{raghavan1989memory}. In an orthogonal categorization of the problem type, \citet{dehghani2017stochastic} introduced the stochastic $k$-server problem, where the requests are drawn from a (potentially time-varying) probability distribution; this setting mimics many real-world problems such as emergency response and micro-transit optimization, where a distribution over the arrival of requests can be approximated using historical data. 

\paragraph{Deep Reinforcement Learning}

The sequential nature of the $k$-server problem naturally leads to it being modeled as a stochastic control process. Surprisingly, this modeling paradigm has been underexplored in prior work. The earliest effort was made by \citet{junior2005k}, who used reinforcement learning (Q-learning) to compute the optimal decisions for small graphs. \citet{lins2019deep} transformed the $k$-server problem into a visual task problem and used reinforcement learning, but neither approach can scale to large graph instances. Our work presents the first decision-theoretic approach to model the $k$-server problem that can scale to large graphs. Moreover, we exploit the information embedded in the local structure of graphs to learn generalist policies that perform well even when the graph topology or the arrival distribution of the requests changes (as long as the change is captured during training of the policy). We point out that such generalist policies are particularly desirable in practice. Consider emergency response as an example, where the underlying graph denotes the road network of a city. Roads may close or be affected by traffic congestion, thus changing the underlying network~\citep{pettet2021hierarchical}. While existing approaches will require time for retraining (a luxury that is unaffordable in time-critical domains such as emergency response), a generalist approach can easily adapt to the changed conditions.

\paragraph{Learning for Combinatorial Optimization on Graphs}
\citet{khalil2017learning} combine a graph embedding with Q-learning to construct solutions to problems such as minimum vertex cover, maximum cut, and the traveling salesman problem, and \citet{kool2019attention} train an attention-based model with policy gradients for routing problems. Both address static problems: the complete instance is known in advance, and a single solution is constructed for it. In the online $k$-server problem, requests are unknown and arrive one at a time, and each decision affects the positions of the servers for all future requests. Architecturally, the action-value of \citet{khalil2017learning} combines the embedding of the candidate node with a pooled embedding of the entire graph. Our decomposition instead restricts the action-dependent term to local information, which lets a policy trained on small graphs run unchanged on large graphs. A Dueling DQN whose advantage term also receives the pooled graph embedding follows the same design as \citet{khalil2017learning}; we compare against it in \cref{sec:dueling}. %

\FloatBarrier
\section{Details of the Analysis of the Global-Local Decomposition}
\label{sec:locality_details}

This section complements \cref{sec:locality}. We first explain why the choice between servers can be expected to depend mainly on local information, then describe how we computed the optimal action-values exactly, and finally present the detailed results.

\subsection{Intuition: What the Choice Between Two Servers Depends On}

For a decision state $\vs = \langle \vx, \sigma \rangle$ (i.e., the request is at a node without a server), dispatching server $a$ yields the immediate reward $-d(x_a, \sigma)$ and the configuration $\vx^{a}$, in which server $a$ is at $\sigma$ and all other servers remain at their locations. Writing $W^*(\vx)$ for the expected optimal value of a configuration before the next request arrives, i.e., $W^*(\vx) = \sum_{v \in \gN} p_v V^*(\langle \vx, v \rangle)$, we have $Q^*(\vs, a) = -d(x_a, \sigma) + \gamma\, W^*(\vx^{a})$, and hence, for two servers $a$ and $b$,
\begin{equation}
Q^*(\vs, a) - Q^*(\vs, b) = \underbrace{d(x_b, \sigma) - d(x_a, \sigma)}_{\text{immediate}} + \gamma \underbrace{\big[ W^*(\vx^{a}) - W^*(\vx^{b}) \big]}_{\text{future}} .
\label{eq:pairwise_split}
\end{equation}
The two configurations $\vx^{a}$ and $\vx^{b}$ are identical except for a single server, which is at $x_b$ in $\vx^{a}$ and at $x_a$ in $\vx^{b}$. All other servers, the arrival probabilities, and the rest of the graph affect both terms $W^*(\vx^{a})$ and $W^*(\vx^{b})$, and their effect largely cancels in the difference unless they are close to $x_a$ or $x_b$. Moreover, the difference between the two future terms is bounded by the distance between the two servers:

\begin{lemma}
\label{lem:one_server}
Let $\vx$ and $\vx'$ be two configurations that differ only in a single server, which is at node $y$ in $\vx$ and at node $y'$ in $\vx'$. Then $|V^*(\langle \vx, v \rangle) - V^*(\langle \vx', v \rangle)| \leq \delta(y, y')$ for every node $v$, where $\delta(y, y') = \max\{d(y, y'), d(y', y)\}$; hence, $|W^*(\vx) - W^*(\vx')| \leq \delta(y, y')$.
\end{lemma}

\begin{proof}
We show that $V^*(\langle \vx', v \rangle) \geq V^*(\langle \vx, v \rangle) - d(y', y)$; the other direction follows by exchanging the roles of $\vx$ and $\vx'$. Starting from $\langle \vx', v \rangle$, consider the policy that imitates an optimal policy started from $\langle \vx, v \rangle$ while keeping track of the single mismatched pair of servers (initially $y$ in $\vx$ and $y'$ in $\vx'$), and let $\Phi$ denote the distance from the mismatched server of the imitating policy to the mismatched server of the optimal policy ($\Phi = d(y', y)$ initially, and $\Phi = 0$ once the configurations coincide). At each request $\sigma'$, one of the following cases occurs:
(i) the optimal policy moves a matched server, which the imitating policy also moves, at the same cost;
(ii) the optimal policy moves its mismatched server to $\sigma'$, and the imitating policy moves its mismatched server to $\sigma'$, which costs at most $\Phi$ more by the triangle inequality, after which the configurations coincide;
(iii) $\sigma'$ is at the mismatched server of the optimal policy, which serves it at zero cost, and the imitating policy moves its mismatched server there at cost $\Phi$, after which the configurations coincide;
(iv) $\sigma'$ is at the mismatched server of the imitating policy, which serves it at zero cost, whereas the optimal policy moves some server $z$ there; the imitating policy saves $d(z, \sigma')$, and the new mismatched pair is at distance at most $d(z, \sigma') + \Phi$.
In every case, the additional cost of the imitating policy in the current step is at most the decrease of $\Phi$. Since $\Phi \geq 0$ and the discount factors $\gamma^t$ are non-increasing, the total discounted additional cost is at most the initial value $\Phi = d(y', y)$.
\end{proof}

Applying \cref{lem:one_server} to the two configurations in \cref{eq:pairwise_split} yields:

\begin{proposition}
\label{prop:pairwise}
For every decision state $\vs$ and servers $a$ and $b$,
\begin{equation}
\Big| \big[ Q^*(\vs, a) - Q^*(\vs, b) \big] - \big[ d(x_b, \sigma) - d(x_a, \sigma) \big] \Big| \leq \gamma\, \delta(x_a, x_b) .
\label{eq:pairwise}
\end{equation}
\end{proposition}

In words, the advantage of dispatching $a$ rather than $b$ is the difference of their distances to the request, plus a correction that is bounded by the distance between the two servers, independently of the size of the graph. The distances of the servers to the request are exactly the scalar inputs of $Q^\textit{local}$, and the correction depends mainly on the neighborhoods of $x_a$ and $x_b$, which $Q^\textit{local}$ observes. Everything that both options have in common, such as the locations of distant servers, is absorbed by $Q^\textit{global}$, which cancels in the comparison (\cref{eq:argmax}). The following experiments quantify how much information beyond the local neighborhoods the correction requires.

\subsection{Exact Computation}

We consider 5 random grids and 5 random trees with unit edge lengths for each of the combinations $(n, k) \in \{(16, 3), (16, 5), (25, 2),$ $(25, 4), (36, 3), (49, 4)\}$, with random arrival probabilities drawn as in \cref{sec:problem_instances}. An instance has $\binom{n}{k} \cdot n$ states, of which $\binom{n}{k}(n-k)$ are decision states, in which the request is at a node without a server; in all other states, the request is served at zero cost and there is no choice between servers. Our instances have up to 9.5 million decision states (\cref{tab:locality_details}). We compute $Q^*$ for $\gamma = 0.99$ by value iteration over all states until the Bellman residual is below $10^{-10}$, and the optimal online policy, which minimizes the expected cost per request, by relative value iteration. We evaluate every policy exactly, by computing its stationary distribution over states and the resulting expected cost per request; Greedy breaks ties uniformly at random, as in our other experiments, and we evaluate it exactly as a stochastic policy. We verified that the stationary cost of the optimal online policy matches the value computed by relative value iteration up to $10^{-9}$ on every instance.

\subsection{Results}
\begin{figure*}[!tbp]
\centering
\includegraphics[width=\textwidth]{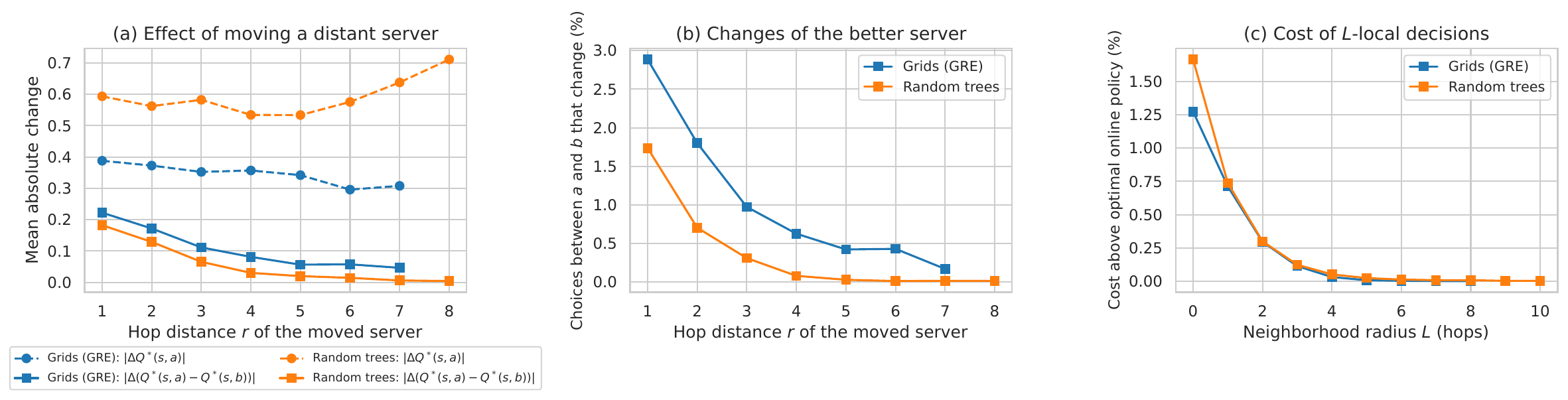}
\caption{Exact analysis on small instances. (a)~Mean absolute change of $Q^*(\vs, a)$ and of $Q^*(\vs, a) - Q^*(\vs, b)$ when a third server at hop distance $r$ from $x_a$, $x_b$, and $\sigma$ is moved by one hop. (b)~Fraction of these moves that change which of the two servers is better. (c)~Cost of selecting servers based only on their $L$-hop neighborhoods, relative to the optimal online policy.}
\label{fig:locality_full}
\end{figure*}
\input{tables/locality_details}
\input{tables/locality_general}

\begin{figure}[!htbp]
\centering
\includegraphics[width=\columnwidth]{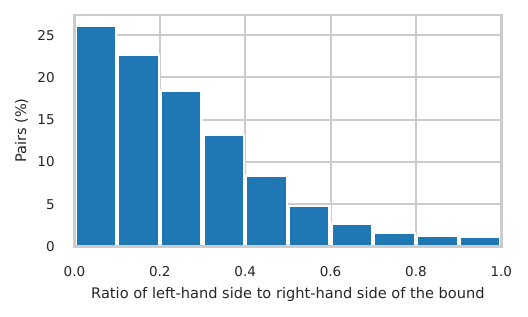}
\caption{Distribution of the ratio between the left-hand side and the right-hand side of \cref{eq:pairwise} over all 600 million combinations of decision states and pairs of servers.}
\label{fig:bound_hist}
\end{figure}

\paragraph{The Bound Holds and Is Rarely Tight}
\Cref{eq:pairwise} holds for all 600 million combinations of decision states and pairs of servers in our instances. \Cref{fig:bound_hist} shows that the correction term is usually far from the bound: for 67\% of the pairs, the left-hand side of \cref{eq:pairwise} is less than 30\% of the right-hand side; the bound is nearly attained (i.e., the ratio is at least 0.9) for only 1.1\% of the pairs.

\paragraph{The Optimal Policy Deviates from Greedy in Few but Important Decisions}
The optimal server is the nearest server in most decision states: weighted by the stationary distribution of the optimal policy, it is not the nearest server in 1.2--6.6\% of the decisions (\cref{tab:locality_details}). Nevertheless, these deviations matter: Greedy is up to 17\% worse than the optimal online policy. A good policy must therefore recognize, from the state, the few situations in which a farther server should be dispatched, for example, to keep a server near a node with high demand.

\paragraph{Distant Servers Do Not Affect the Choice}
For every decision state and every pair of servers $a$ and $b$, we move a third server to each of its neighboring nodes, and we measure the change in $Q^*(\vs, a)$ and in $Q^*(\vs, a) - Q^*(\vs, b)$ as a function of the hop distance $r$ of the moved server from $x_a$, $x_b$, and $\sigma$ (taking the minimum before and after the move), weighting states by the stationary distribution of the optimal policy. \Cref{fig:locality_full} shows that $Q^*(\vs, a)$ changes by a similar amount regardless of $r$, whereas the change in the difference decreases quickly with $r$, and the better of the two servers changes in less than 1\% of the cases for $r \geq 3$.

\paragraph{Local Decisions Are Near-Optimal}
For each radius $L$, let the $L$-hop view of server $a$ consist of the locations of the servers within $L$ hops of $x_a$, the location of the request if it is within $L$ hops, and the distance $d(x_a, \sigma)$. We fit the decomposition $Q^*(\vs, a) \approx g(\vs) + f(\text{view}_L(\vs, a))$ that our architecture imposes by weighted least squares, with weights given by the stationary distribution of the optimal policy, and we evaluate the policy that selects the server with the highest $f$. If the fitted decomposition deviates from the true differences $Q^*(\vs, a) - Q^*(\vs, b)$ by at most $\varepsilon$ in a state, then this policy loses at most $\varepsilon$ in that state compared to the optimal action; hence, the quality of the decomposition directly determines the quality of local decisions. \Cref{tab:locality_details} shows that the $L$-local policy is within 0.8\% of the optimal online policy for $L = 2$ and within 0.2\% for $L = 4$ on every setting, while our generalist policy uses $L = 10$ graph-convolutional layers.

\paragraph{Our Generalist Policy}
Finally, we evaluate our generalist policy exactly on the same instances. As shown in \cref{tab:locality_details}, it selects the optimal server in 90--96\% of the decisions and is within 0.6--2.0\% of the optimal online policy for $k = n/6$ and $k = n/12$; for $k = n/3$ (i.e., $n = 16$, $k = 5$), a server density that it did not encounter during training, the gap is larger (see also \cref{sec:server_counts}).

\subsection{Weighted and Directed Graphs}
\label{sec:locality_general}
The instances above have unit edge lengths. To test whether local decisions remain near-optimal on more complex graphs, we repeated the analysis on 125 further instances: for each of the six combinations of $n$ and $k$ above, five random grids (GRE) with random edge lengths, five directed grids with unit edge lengths, five directed grids with random edge lengths, and five random trees with random edge lengths (with edge lengths drawn as in \cref{sec:numerical}); and the SF network with $k \in \{2, 3, 4\}$ and the EM network with $k \in \{2, 3\}$, both with real travel times (EM is directed). The $L$-hop views are defined by the number of hops, ignoring edge lengths and directions, whereas the distances to the request are travel distances.

\Cref{tab:locality_general} shows the results. \Cref{eq:pairwise} holds in all 1.2 billion combinations of decision states and pairs of servers. %
Local decisions remain near-optimal: on average, the best policy based on 2-hop views is within 0.13--1.10\% of the optimal online policy in every class, and the best policy based on 4-hop views is within 0.63\%, whereas Greedy is 3.2--24.5\% above the optimal online policy. Locality is weakest on random trees with random edge lengths, where nodes that are few hops apart can be far apart in travel time; on the worst of these instances, the best 2-hop and 4-hop policies are 7.8\% and 7.7\% above the optimal online policy.

\subsection{Limitations of the Analysis}
Computing $Q^*$ exactly is only possible for small instances, and majority of our experiments use graphs with unit edge lengths (see \cref{sec:locality_general} for weighted and directed graphs). \Cref{prop:pairwise} holds for any positive edge lengths and for directed graphs, since its proof only uses the triangle inequality; the experiments show how much of the correction term depends on local information in practice.

\FloatBarrier
\section{Ablation Study}
\label{sec:ablation}

Our approach has three main components: the backbone (i.e., convolution layers), the global estimator $Q^\text{global}$, and the local estimator $Q^\text{local}$. The convolutional layers cannot be omitted since the global-local decomposition would then be impossible, and there would be nothing left of our proposed approach. The local estimator $Q^\text{local}$ cannot be omitted since this would make the action-value estimates $Q(\vs, a)$ independent of the action $a$. However, it is possible to omit the global estimator $Q^\text{global}$. To demonstrate the importance of including the global estimator $Q^\text{global}$ in our approach, we conducted an ablation study, both for policies trained on a single MDP instance and for generalist policies.

\begin{figure*}[!tbp]
\centering
\includegraphics[width=\textwidth]{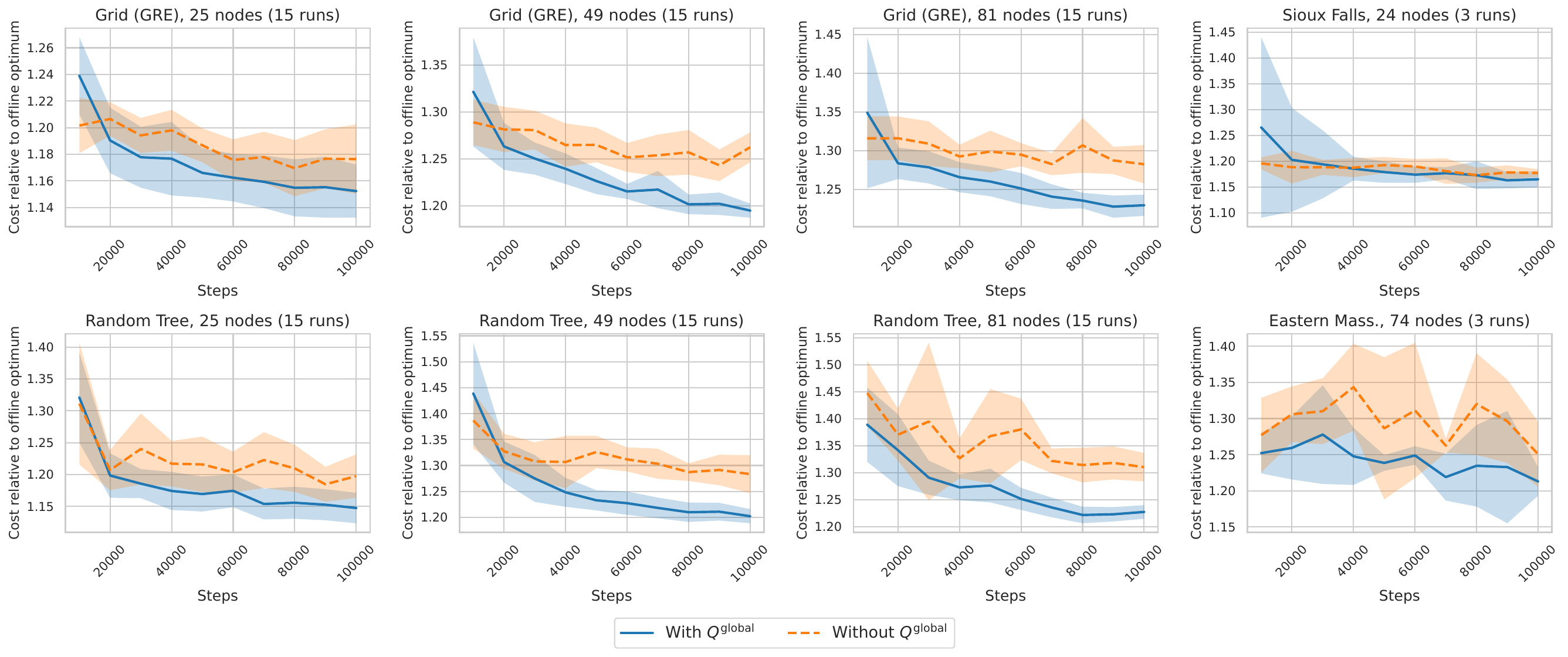}
\caption{Learning curves of GCN DQN with and without $Q^\text{global}$, trained on individual MDP instances. The vertical axis is the cost relative to the optimal offline solution on a fixed set of validation request sequences (lower is better). Lines show the mean over instances and random seeds (the number of runs is given in each title), and shaded areas show 95\% confidence intervals.}
\label{fig:ablation_studies_1}
\end{figure*}

\paragraph{Policies Trained on a Single MDP Instance}
We trained GCN DQN with and without $Q^\text{global}$ on 32 MDP instances (5 random grids and 5 random trees with 25, 49, and 81 nodes each, as well as the SF and EM networks), using 3 random seeds per instance. Every 10,000 steps, we evaluated the current policy on a fixed set of request sequences that are separate from the evaluation sequences, measuring its cost relative to the optimal offline solution. \cref{fig:ablation_studies_1} shows the resulting learning curves, and \cref{tab:ablation} shows the performance of the trained policies with the evaluation protocol of \cref{tab:results}. With $Q^\text{global}$, learning is faster after the first few thousand steps and converges to better policies: the trained policy with $Q^\text{global}$ outperforms the policy without $Q^\text{global}$ in all 96 runs, and the difference grows with the size of the graph.

\begin{figure*}[!tbp]
\centering
\includegraphics[width=0.75\textwidth]{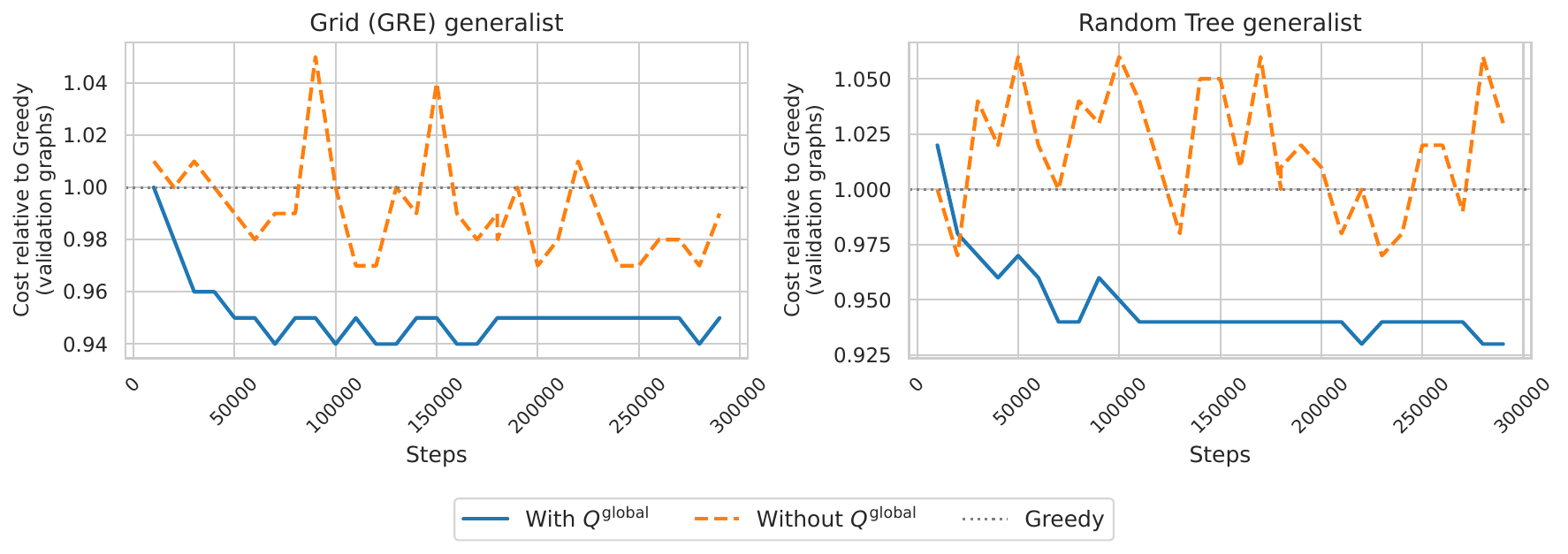}
\caption{Training of generalist policies with and without $Q^\text{global}$. The vertical axis is the cost of the policy relative to the cost of Greedy on the validation graphs (lower is better; the dotted line marks the performance of Greedy).}
\label{fig:ablation_generalist}
\end{figure*}

\paragraph{Generalist Policies}
We also trained generalist policies for grids and trees without $Q^\text{global}$, using the same training process as for our generalist policies. \cref{fig:ablation_generalist} shows their performance on the validation graphs during training. With $Q^\text{global}$, the generalist policies outperform Greedy after a few thousand steps and continue to improve, while without $Q^\text{global}$, they remain close to the performance of Greedy throughout training. Evaluated on graphs with up to 4096 nodes, the generalist policies without $Q^\text{global}$ are worse than our generalist policies on every graph class and size, and the gap grows with the size of the graph (e.g., for random trees with 1024 nodes, the relative cost increases from 1.217 to 1.354).

\input{tables/ablation_generalist}

\begin{table}[!htbp]
\centering
\caption{Episodic travel cost of GCN DQN trained on individual MDP instances with and without $Q^\text{global}$ (lower is better; mean $\pm$ standard deviation over instances and random seeds).}
\label{tab:ablation}
\footnotesize
\begin{tabular}{lrll}
\toprule
Type & Size $n$ & With $Q^\text{global}$ & Without $Q^\text{global}$ \\
\midrule
SF & 24 & \textbf{1.174 ± 0.003} & 1.188 ± 0.004 \\
EM & 74 & \textbf{1.244 ± 0.005} & 1.297 ± 0.004 \\
\hline
\multirow[c]{3}{*}{Grid (GRE)} & 25 & \textbf{1.163 ± 0.033} & 1.178 ± 0.029 \\
 & 49 & \textbf{1.215 ± 0.012} & 1.248 ± 0.012 \\
 & 81 & \textbf{1.244 ± 0.015} & 1.287 ± 0.021 \\
\hline
\multirow[c]{3}{*}{Random Tree} & 25 & \textbf{1.151 ± 0.041} & 1.182 ± 0.040 \\
 & 49 & \textbf{1.218 ± 0.023} & 1.274 ± 0.016 \\
 & 81 & \textbf{1.238 ± 0.018} & 1.301 ± 0.024 \\
\bottomrule
\end{tabular}
\end{table}

\section{Comparison with Dueling DQN}
\label{sec:dueling}
\input{tables/dueling}
\input{tables/dueling_servers}
Our decomposition resembles Dueling DQN~\citep{wang2016dueling} (\cref{sec:decomposition}). To test whether restricting the action-dependent term to local information matters, we compare our approach with a Dueling DQN that uses the same graph-convolution backbone, the same training procedure, and the same random seeds.

\paragraph{Architectures}
Let $\bar{\vh} = \operatorname{AvgPool}\big(\mH^{(L)}\big)$ denote the average of the node embeddings, i.e., the input of $Q^\textit{global}$. Our approach estimates
\begin{equation*}
Q(\vs, a) = \vw^{\textit{global}\top} \bar{\vh} + b^{\textit{global}} + \operatorname{MLP}^{\textit{local}}\big(\emH^{(L)}_{x_a-}, \, d(x_a, \sigma)\big) .
\end{equation*}
Dueling DQN estimates a state value $V(\vs) = \vw^{V\top} \bar{\vh} + b^{V}$ and an advantage $A(\vs, a) = \operatorname{MLP}^{A}\big(\bar{\vh}, \, \emH^{(L)}_{x_a-}, \, d(x_a, \sigma)\big)$, and combines them with the mean subtraction of \citet{wang2016dueling}:
\begin{equation*}
Q(\vs, a) = V(\vs) + A(\vs, a) - \frac{1}{k} \sum_{b=1}^{k} A(\vs, b) .
\end{equation*}
Thus, $V$ has the same form as $Q^\textit{global}$, and $A$ has the same form as $Q^\textit{local}$, except that it also receives the pooled embedding of the entire graph; as in the action-value estimator of \citet{khalil2017learning}, the action-dependent term therefore has access to a summary of the entire state. Both networks have about 0.3 million parameters (308{,}354 for ours and 312{,}450 for Dueling DQN). %

\paragraph{Training and Evaluation}
We trained both architectures exactly as our generalist policy (\cref{sec:numerical}): on the same population of random graphs with $25$--$81$ nodes and $k = n/6$ servers, with the same hyperparameters and 600{,}000 training steps, selecting the checkpoint on validation graphs that are separate from the test graphs. One training run takes about 3 hours on one GPU for either architecture, and the time per training step is the same. We trained 10 policies with our architecture and 5 with Dueling DQN, each with a different random seed, and we evaluate every policy under the protocol of \cref{tab:results}.
In addition to the graphs of \cref{tab:results}, we evaluate on three road networks that are larger than SF and EM: Anaheim (344 nodes), Barcelona (819 nodes), and Winnipeg (893 nodes), from the Transportation Networks for Research repository~\citep{Bstabler}, using free-flow travel times as edge lengths. None of these graphs is seen during training.

\paragraph{Results}
\Cref{tab:dueling} shows that on graphs of the training sizes, both architectures perform similarly (the mean difference is 0.002; our approach has the lower mean in 7 of 10 settings). Under transfer, our approach has the lower mean on all larger grids and all new road networks.
\Cref{tab:dueling_servers} shows transfer to other numbers of servers: with fewer servers ($k = n/12$), our approach has the lower mean in 10 of 11 settings and the same mean in the remaining one; with more servers ($k = n/3$), it has the lower mean in 9 of 11 settings.
Our approach also converges faster: with the same five seeds for both architectures, the validation cost first reaches $0.89 \times$ the cost of Greedy after 122{,}000 training steps on average, compared to 196{,}000 for Dueling DQN, and the best validation cost is $0.869$ versus $0.872$ times the cost of Greedy.
Hence, restricting the action-dependent term to local information does not reduce performance on graphs of the training sizes, and it improves transfer to larger graphs, new road networks, and other numbers of servers, which is the goal of a generalist policy.

\FloatBarrier
\section{Comparison of Reinforcement Learning Algorithms}
\label{sec:rl_algorithms}
\input{tables/rl_algorithms}
Our architecture for action-value decomposition does not depend on the algorithm used to train it. To verify that our choice of classical DQN does not limit performance, we trained generalist policies with the same architecture using three alternative algorithms, and we compare them with DQN in \cref{tab:rl_algorithms}.

\paragraph{Setup}
These experiments use graphs with unit edge lengths (for EM and SF, only the topology of the real networks is used). For each algorithm, we trained two generalist policies with our global-local architecture, one on random grids and one on random trees; the EM and SF networks are evaluated with the policy trained on grids. All variants use the same network (4 graph-convolutional layers for grids and 8 for trees, with 128 hidden channels), the same training instances (random graphs with 25, 49, and 81 nodes and $k = n/6$ servers, regenerated periodically during training), the same number of training steps, and the same checkpoint selection on validation graphs that are separate from the evaluation graphs. The policies trained with DQN are the same as the policies with $Q^\textit{global}$ in \cref{tab:ablation_generalist}. All variants are evaluated with the protocol of \cref{tab:results} on the graphs of \cref{tab:results_unit}, including the large graphs to which the policies are applied without retraining. We did not tune the hyperparameters of the alternative algorithms separately; they use the hyperparameters of DQN wherever applicable.

\paragraph{Algorithms}
\emph{Double DQN}~\citep{van2016deep} selects the action in the target with the online network and evaluates it with the target network, which reduces the overestimation of action-values.
\emph{Rainbow-style}: we combine Double DQN with two further components of Rainbow~\citep{hessel2018rainbow}, namely 3-step returns and proportional prioritized experience replay (with priority exponent $0.6$ and importance-sampling exponent annealed from $0.4$ to $1$). We omit the distributional value head and noisy networks, since the former would replace the scalar action-values of our decomposition and the latter would replace our exploration scheme; the dueling component of Rainbow is already present in a different form, as our global-local decomposition.
\emph{PPO}~\citep{schulman2017proximal} is a policy-gradient method, which we apply to the same network: the local values $Q^{\text{local}}(\vs^{\text{local}}_{x_a}, a)$ of the servers serve as the logits of a softmax policy over servers, and the global value $Q^{\text{global}}(\vs)$ serves as the critic. We use generalized advantage estimation ($\lambda = 0.95$), a clipping parameter of $0.2$, rollouts of 8 steps, and 4 optimization epochs per rollout, so that PPO uses the same number of environment steps and gradient updates as DQN. Since the action with the highest logit is also the action with the highest $Q(\vs, a)$, PPO policies are deployed in exactly the same way as DQN policies.

\paragraph{Results} Double DQN performs comparably to DQN: it is slightly better on grids and slightly worse on trees, with differences well within the variation across request sequences. PPO performs on par with DQN on grids and slightly worse on trees, and the Rainbow-style variant is clearly worse, particularly on grids. With every algorithm, the policies remain applicable to graphs far larger than the training graphs, and all variants except the Rainbow-style variant on grids, EM, and SF outperform Greedy on every graph class and size. These results show that the effectiveness of our approach stems from the architecture and the representation of MDP instances rather than from the choice of training algorithm, and that classical DQN, which also allows a fair comparison with the learning-based baseline of \citet{lins2019deep}, is a sufficient choice.

\FloatBarrier
\section{Extended Description of Baseline Policies}
\label{sec:detailed_baselines}

We compare our proposed approach to several baselines, which represent a wide spectrum of strategies and algorithms for addressing the $k$-server problem, ranging from simple heuristics to RL-based approaches.

\emph{Greedy Policy}: The greedy policy is a widely used benchmark in the \(k\)-server problem, the idea of which is to send the nearest available server to the request \citep{bertsimas2019k}. To elaborate, at time \(t\), it selects the server action \(a\) that minimizes the shortest path distance from the location of server \(a\) at time \(t\), \(x_a^t\), to the current request location~\(\sigma^t\):
\begin{equation}
    \pi_{\text{greedy}}(\vs^t) = \arg\min_{a \in \gA} d(x_a^t, \sigma^t) ,
\end{equation}
breaking ties uniformly at random.
This policy aims to minimize the travel distance between the servers and the current request, making a locally optimal decision at each time step.

\emph{MLP DQN}: 
Our MLP DQN baseline is similar to the approach proposed by \citet{lins2019deep} since both are trained using deep Q-learning; however, our MLP DQN baseline is built on a more capable architecture.
\citet{lins2019deep} propose an MLP with only 1 hidden layer having 64 to 1024 neurons with sigmoid activation. 
We performed a hyperparameter search to find a better architecture; in our experiments, we use an MLP with 2 hidden layers that have $12 \times n$ neurons with ReLU activation. 
Further, we represent the state using two $n$-element vectors, $\bm{1}_{\{v \,\in\, \vx\}}$ and $\bm{1}_{\{v \,=\, \sigma\}}$ (i.e., 1-hot encoding the server and request locations), while \citet{lins2019deep} propose to represent the state using a single $n$-element vector: $\bm{1}_{\{v \,\in\, \vx\}} - 0.5 \times \bm{1}_{\{v \,=\, \sigma\}}$.
\cref{tab:MLPDQNvsLins} compares the MLP DQN policy to the approach proposed by \citet{lins2019deep} in terms of the episodic travel cost relative to the optimal offline solution (lower is better) on grid and tree graphs of various sizes.
Both were trained with the same number of training steps and evaluated on the same sets of graphs.
The results demonstrate that MLP DQN outperforms the approach of \citet{lins2019deep} on every graph, and that the gap grows with the size of the graph.

\input{tables/output_table_rebuttal_lins}

\emph{Harmonic}: Harmonic is an algorithm that for $k \geq 2$ for the $k$-server problem is $O(2^k \log k)$-competitive against an adaptive online adversary \citep{10.1145/331605.331606}. It works by deciding which server should handle a new request based on their distances from the request location. Servers closer to the request location have a higher chance of being chosen. The algorithm calculates the probability for each server to be selected, and this probability is influenced by the inverse of their distance from the request location. The normalization factor helps ensure that these probabilities are correctly balanced.

The Harmonic policy, denoted by $\pi_{\text{Harmonic}}$, selects each server $a$ with probability
\[
\Pr\big[\pi_{\text{Harmonic}}(\vs^t) = a\big] = \frac{1 / d(x_a^t, \sigma^t)}{\sum_{b \in \gA} 1 / d(x_b^t, \sigma^t)} .
\]
In words, the Harmonic policy at time $t$ selects each server $a$ at random, with probability inversely proportional to the distance from its location $x_a^t$ to the location $\sigma^t$ of the current request. This probability-based approach aims to favor servers that are closer to the request location, with the normalization factor ensuring the correct balance of probabilities.

\emph{Balance}: Balance is a deterministic algorithm aimed at maintaining roughly equal total distances traveled by all servers. The interest in using the Balance algorithm as a benchmark stems from its $k$-competitiveness on metric spaces with $k+1$ points~\citep{manasse1990competitive}, making it a reasonable choice for evaluating the performance of algorithms, and its simplicity, making it a suitable baseline for comparison against more complex algorithms.

Let $D_a^t$ denote the total distance traveled by server $a$ before time $t$, i.e., $D_a^t = \sum_{j < t:\, a^j = a} d(x_a^j, \sigma^j)$. The algorithm selects the server that minimizes the sum of this distance and the distance to the new request location:
\[
\pi_{\text{Balance}}(\vs^t) = \underset{a \in \gA}{\arg\min} \, \left( D_a^t + d(x_a^t, \sigma^t) \right) .
\]
In words, the Balance policy at time $t$ selects the server action $a$ that minimizes the sum of the distance that server $a$ has traveled to serve previous requests and the distance from its location $x_a^t$ at time $t$ to the current request location $\sigma^t$. This algorithm aims to distribute the workload among servers, maintaining roughly equal total distances traveled.

\emph{WFA}: The Work Function Algorithm (WFA) \citep{Borodin1998OnlineCA} is a server allocation optimization approach for a sequence of requests, modeled as a flow optimization problem. We use WFA because it stands out as one of the most important online algorithms for the $k$-server problem, addressing both theoretical competitiveness and practical performance concerns \citep{Rudec}. Distinguished by its utilization of comprehensive historical data, the WFA contrasts with simpler online methods in making informed online decisions \citep{bertsimas2019k}. 

The algorithm constructs a directed graph, where nodes represent sources (e.g., initial server locations, requests) and sinks (e.g., the final server configuration, the end of the process). Edges in the graph are assigned capacities and weights to depict the flow of resources and associated costs. The algorithm seeks to find the optimal flow through the graph, minimizing the overall cost by balancing offline and online optimization terms. In our experiments, WFA considers the 100 most recent requests. We study the effect of this history length in \cref{sec:wfa_window}.

Since WFA has to observe a substantial number of requests within an episode before it reaches its peak performance, we have to establish a fair comparison between WFA and other methods, which either consider ground-truth arrival probabilities $\vp$ (e.g., our approach) or do not consider probabilities at all (e.g., Greedy). Therefore, any comparison between the WFA and other methods starts only after WFA has observed a predefined number of requests (100 requests in our experiments), which arrive according to the same distribution. This \textit{burn-in period} ensures that the comparison accurately reflects the capabilities of WFA, which bases its decisions on the history of past requests. 
Since approaches that take ground-truth probabilities $\vp$ as input could have an advantage, we provide further experimental results in \cref{sec:numerical_unknown_arrival} from a setting where other methods take estimated arrival probabilities as input (instead of ground-truth probabilities).

\subsection{History Length of WFA}
\label{sec:wfa_window}
To check that considering the 100 most recent requests does not limit WFA, we also ran WFA with histories of 25, 50, 200, and 400 requests on the graphs of \cref{tab:results} with up to 81 nodes (\cref{tab:wfa_window}). Longer histories improve WFA only slightly: from 100 to 200 requests, the cost decreases by at most 0.019 (on the 81-node grids) and by at most 0.010 on the other graphs, and 400 requests give the same cost as 200 requests on every graph where we could run them. Shorter histories are worse, especially on larger graphs (e.g., 1.629 with 25 requests versus 1.454 with 100 requests on the 81-node grids). In contrast, the running time grows quickly with the history length: on graphs with 49--81 nodes, one episode of 4000 requests took 2--6 minutes with a history of 50 requests, but 31--76 minutes with a history of 200 requests (on one CPU core of a shared machine). Hence, 100 requests is close to the shortest history that gives nearly the best cost of WFA, and the WFA results in the paper are not limited by the history length.

\input{tables/wfa_window}

\subsection{WFA and Lins et al.\ on Large Graphs}
\label{sec:large_baselines}
In the main results, WFA and the learning-based baselines that are trained for individual instances are evaluated only on graphs with up to 81 nodes. To compare against them on large graphs as well, we evaluated WFA and the approach of \citet{lins2019deep} on graphs with 1024--4096 nodes and on the three road networks with real travel times that we introduce in \cref{sec:dueling} (Anaheim, Barcelona, and Winnipeg, with 344--893 nodes).

\paragraph{WFA}
We use the same implementation as in our main results (considering the 100 most recent requests), but we solve the $k$ minimum-cost flow problems of each decision in parallel, which does not change the decisions. On graphs with 1024 nodes, a single decision still takes about one minute on one CPU core; hence, we evaluate WFA on one episode (of 4000 requests) for each of the five graphs per type with 1024 nodes, on one graph per type with 2025 nodes, and on 25, 10, and 10 episodes of the road networks, while graphs with 4096 nodes are out of reach. \Cref{tab:large_baselines} compares all methods on exactly these episodes: WFA is worse than Greedy on all of these graphs, and our generalist policy has the lowest cost on every graph.

\paragraph{Lins et al.}
The approach of \citet{lins2019deep} cannot be transferred between graphs, so we train one model for each test graph, using as many environment transitions as for training our generalist policy (600k), and ten times as many (6M) on the graphs with 1024 nodes. \Cref{tab:lins_large} shows that its cost is 17.6--28.9 times the cost of the optimal offline solution on graphs with 1024--4096 nodes, and 8.7--17.5 times on the road networks (\cref{tab:large_baselines}), far above even Greedy; ten times more training does not improve it. Training these models takes 38--180 minutes for each graph on two CPU cores, i.e., about 52 hours in total for the 30 large graphs, whereas our single generalist policy, which is applied to all graphs, is trained in about 3 hours on one GPU.

\input{tables/large_baselines}
\input{tables/lins_large}

\FloatBarrier
\section{Variation Across Training Runs}
\label{sec:runs}
\input{tables/runs}The results in \cref{tab:results} are obtained with one trained policy for each learning-based method (and for each graph in the case of GCN DQN and MLP DQN). To quantify how much the results depend on the random seed of training, we repeated the training of every learning-based policy of \cref{tab:results} with different random seeds: 5 runs of GCN DQN and of MLP DQN for every graph with up to 81 nodes and for SF and EM, and 10 runs of our generalist policy. The new runs of our generalist policy select their checkpoints on validation graphs that are separate from all test graphs.
\Cref{tab:runs} shows that the variation across training runs is small: the standard deviation of our generalist policy across runs is 0.006--0.019 on every row except the directed grids with 81 nodes (0.048), on which the cost also varies most across episodes, and the policy of \cref{tab:results} is within 0.03 of the mean of the new runs on every row. The comparison between the methods is the same as in \cref{tab:results}, except on EM, where our generalist policy and the per-graph GCN DQN policies have the same mean cost over runs (1.235).

\FloatBarrier
\section{Additional Results}
\label{sec:additional_results}

\begin{figure*}[!tbp]
\centering
\includegraphics[width=\textwidth]{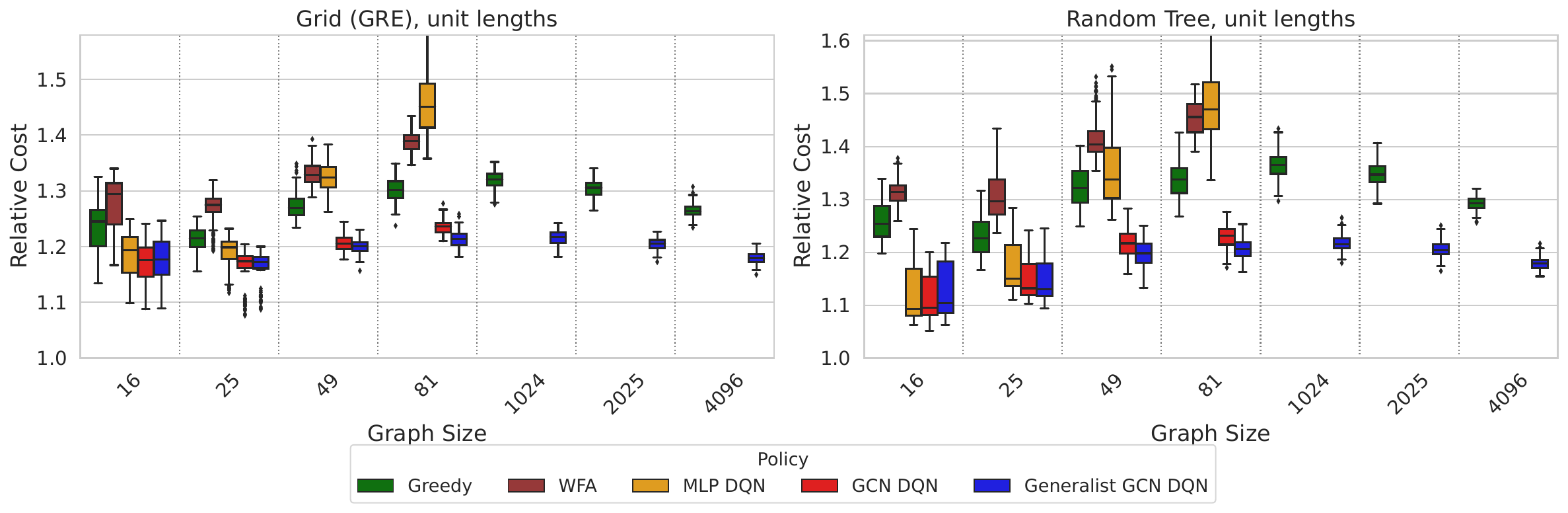}
\caption{Episodic travel cost relative to the offline cost on random grids and random trees with unit edge lengths (lower is better).}
\label{fig:results_unit}
\end{figure*}

\begin{figure*}[!tbp]
\centering
\includegraphics[width=\textwidth]{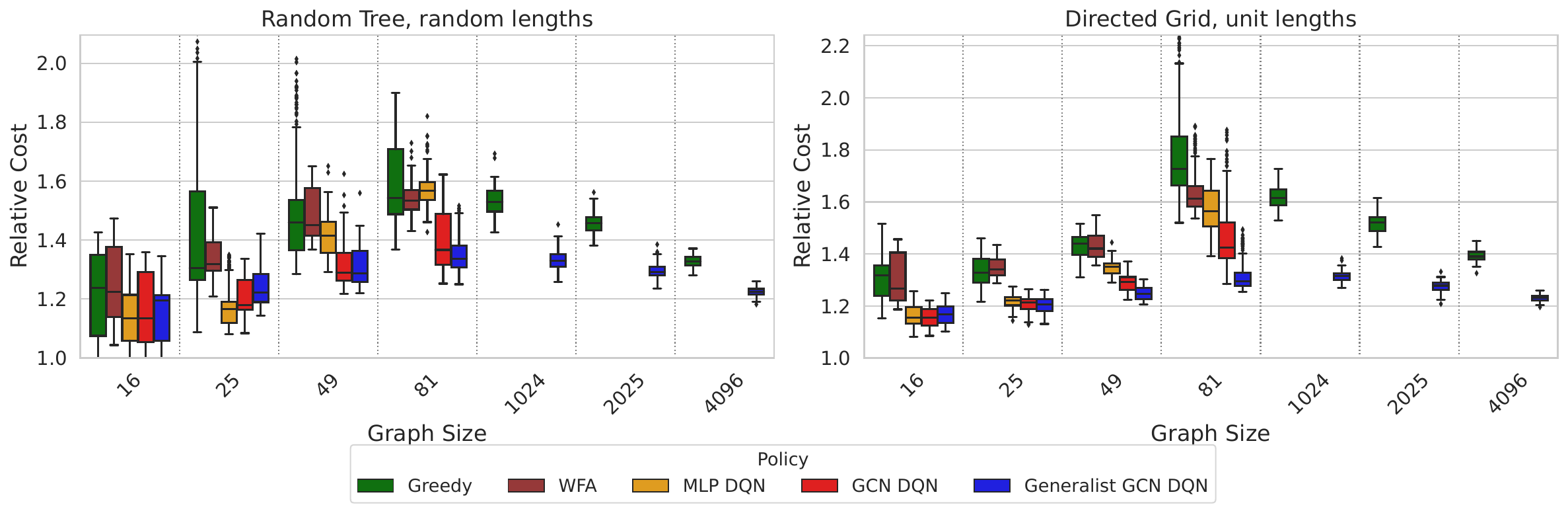}
\caption{Episodic travel cost relative to the offline cost on random trees with random edge lengths and on random directed grids with unit edge lengths (lower is better).}
\label{fig:results_trees_directed}
\end{figure*}

\begin{figure*}[!tbp]
\centering
\includegraphics[width=\textwidth]{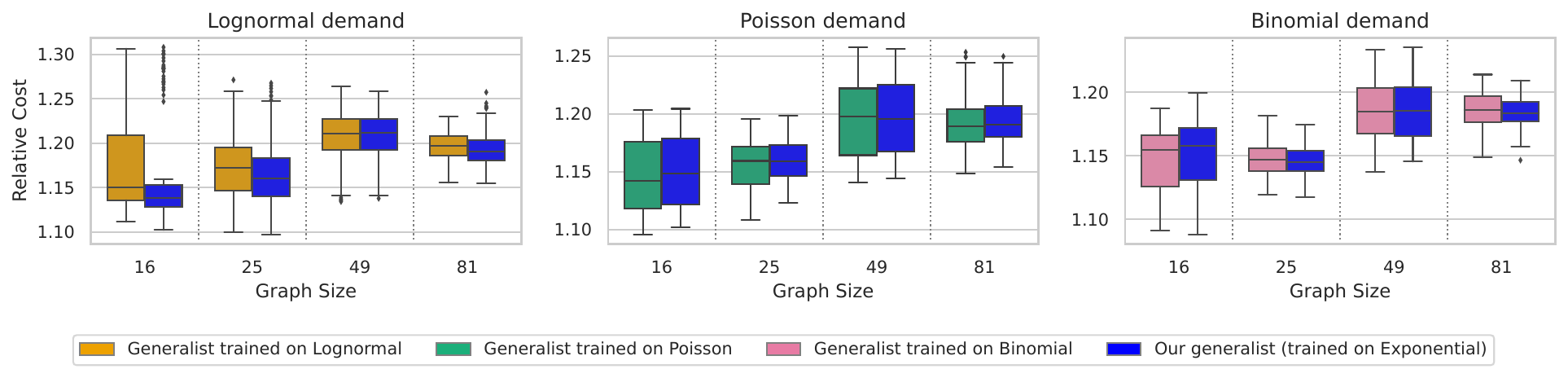}
\caption{Robustness of our generalist policy to distribution shifts on random trees with unit edge lengths (see \cref{fig:dist_shift}). Travel costs are relative to the offline cost (lower is better).}
\label{fig:dist_shift_tree}
\end{figure*}

\cref{tab:results_unit} and \cref{fig:results_unit} show results on random grids and random trees with unit edge lengths, as well as on the topologies of the EM and SF networks with unit edge lengths; \cref{tab:results_trees_weighted} shows results on random trees with random edge lengths, and \cref{tab:results_directed_unit} on random directed grids with unit edge lengths (see also \cref{fig:results_trees_directed}). In all of these settings, the same generalist policy as in \cref{tab:results} performs best on all graphs with more than 25 nodes, while instance-specific policies (GCN DQN or MLP DQN) perform best on some of the smallest graphs. \cref{fig:dist_shift_tree} shows that our generalist policy is also robust to distribution shifts in arrival rates on random trees, matching the performance of generalist policies trained with the evaluation distributions, as on grids (\cref{fig:dist_shift}).

\input{tables/table_app_unit}
\input{tables/table_app_trees_weighted}
\input{tables/table_app_directed_unit}

\FloatBarrier
\section{Different Numbers of Servers}
\label{sec:server_counts}

In our main experiments, the number of servers is $k = n/6$. To evaluate transferability with respect to the number of servers, we also evaluate our generalist policy on instances with fewer servers ($k = n/12$) and more servers ($k = n/3$). Our generalist policy was trained only on instances with $k = n/6$; hence, these results show its performance on server densities that it has not encountered during training. For comparison, we also trained generalist policies specifically for each server density, which serve as specialized baselines.

\paragraph{Setup}
Since these experiments focus on how close the policies come to the best achievable performance, we compare them to the optimal online policy, rather than to the optimal offline solution. We compute the optimal online policy exactly by solving the MDP with relative value iteration, which minimizes the expected cost per request; this is feasible only for small instances, since the number of states grows combinatorially with $n$ and $k$. For each graph class and combination of $n$ and $k$, we use 5 random graphs with random request arrival probabilities, and we evaluate each policy on 10 episodes of 2000 requests, discarding the first 100 requests as burn-in. We report the cost of each policy relative to the cost of the optimal online policy on the same request sequences.

\paragraph{Results}
\Cref{tab:server_counts} shows that our generalist policy remains close to the optimal online policy for every number of servers: about 2\% for $k = n/12$ and $k = n/6$, and within 9\% for $k = n/3$, while Greedy is up to 22\% worse than optimal. With fewer servers, our generalist policy performs similarly to the generalist policies trained specifically for that density; with more servers, the gap to the specialized policies is larger, particularly on random trees, but our generalist policy still outperforms Greedy by a wide margin. This shows that a single generalist policy can be applied to instances with a different number of servers than those seen during training.

\begin{table}[!htbp]
\centering
\caption{Travel cost relative to the optimal online policy (lower is better) for different numbers of servers $k$. Our generalist policy was trained only with $k = n/6$; specialized generalist policies were trained with the same $k$ as in the evaluation. Mean $\pm$ standard deviation over 5 random graphs.}
\label{tab:server_counts}
\footnotesize
\setlength{\tabcolsep}{3pt}
\resizebox{\columnwidth}{!}{%
\begin{tabular}{llrrlll}
\toprule
Type & Density & $n$ & $k$ & Greedy & Specialized & Ours \\
\midrule
\multirow[c]{8}{*}{\rotatebox{90}{Grid (GRE)}}
 & $n/12$ & 25 & 2 & 1.023 ± 0.009 & \textbf{1.006 ± 0.008} & 1.008 ± 0.002 \\
 & $n/12$ & 49 & 4 & 1.040 ± 0.009 & \textbf{1.009 ± 0.003} & 1.014 ± 0.003 \\
 & $n/12$ & 64 & 5 & 1.046 ± 0.007 & \textbf{1.014 ± 0.004} & 1.019 ± 0.004 \\
 & $n/6$ & 16 & 3 & 1.059 ± 0.019 & 1.014 ± 0.012 & \textbf{1.012 ± 0.007} \\
 & $n/6$ & 25 & 4 & 1.063 ± 0.018 & \textbf{1.013 ± 0.003} & 1.018 ± 0.003 \\
 & $n/6$ & 36 & 6 & 1.076 ± 0.010 & \textbf{1.015 ± 0.007} & \textbf{1.015 ± 0.006} \\
 & $n/3$ & 16 & 5 & 1.165 ± 0.037 & \textbf{1.038 ± 0.013} & 1.039 ± 0.013 \\
 & $n/3$ & 25 & 8 & 1.153 ± 0.045 & \textbf{1.046 ± 0.024} & 1.066 ± 0.045 \\
\hline
\multirow[c]{8}{*}{\rotatebox{90}{Random Tree}}
 & $n/12$ & 25 & 2 & 1.039 ± 0.017 & \textbf{1.002 ± 0.002} & 1.020 ± 0.020 \\
 & $n/12$ & 49 & 4 & 1.075 ± 0.025 & \textbf{1.008 ± 0.002} & 1.019 ± 0.005 \\
 & $n/12$ & 64 & 5 & 1.082 ± 0.016 & \textbf{1.009 ± 0.004} & 1.021 ± 0.008 \\
 & $n/6$ & 16 & 3 & 1.140 ± 0.054 & 1.030 ± 0.033 & \textbf{1.019 ± 0.016} \\
 & $n/6$ & 25 & 4 & 1.093 ± 0.021 & 1.015 ± 0.006 & \textbf{1.011 ± 0.005} \\
 & $n/6$ & 36 & 6 & 1.123 ± 0.038 & 1.026 ± 0.011 & \textbf{1.018 ± 0.004} \\
 & $n/3$ & 16 & 5 & 1.173 ± 0.077 & \textbf{1.033 ± 0.040} & 1.072 ± 0.057 \\
 & $n/3$ & 25 & 8 & 1.219 ± 0.053 & \textbf{1.054 ± 0.030} & 1.083 ± 0.029 \\
\bottomrule
\end{tabular}%
}
\end{table}

\FloatBarrier
\section{Numerical Evaluation with Unknown Arrival Probabilities}
\label{sec:numerical_unknown_arrival}

Since WFA has to observe a substantial number of requests within an episode before it reaches its peak performance~\citep{bertsimas2019k}, we implement a fair comparison by introducing a burn-in period of 100 requests for WFA, all arriving under the same distribution, and present these results in the main text. However, acknowledging potential skepticism about providing an unfair advantage to other methods, which possess perfect information about the arrival probabilities, we conduct additional experiments using \textit{estimated arrival probabilities}.

\paragraph{Estimated Arrival Probabilities Setting.} This setting compares other methods with WFA by applying them using estimated arrival probabilities $\hat{\vp}$ instead of ground-truth probabilities $\vp$. 
In this setting, initially, none of the methods have access to any information about arrival probabilities $\vp$.
For the very first request, the arrival probabilities are assumed to be uniform, i.e., $\hat{p}_v = 1 / n$.
As requests are received, these estimated probabilities are iteratively updated to be empirical probabilities based on the observed requests.
Hence, in this setting, all methods have access to the same information as WFA.

The estimated arrival probability $\hat{p}_v^t$ at time $t \geq 1$ for a request originating from node $v$ is %
\[
\hat{p}_v^t = \frac{\sum_{i=0}^{t-1} I(\sigma^i = v)}{t}
\]
where $I(\sigma^i = v)$ is an indicator function that equals $1$ if the $i$-th request originated from node $v$, and $0$ otherwise.
In other words, $\hat{p}_v^t$ is the empirical probability based on the history of requests observed within an episode.

This iterative update continues as more requests are received over time, %
eventually converging to the real probability distribution of a particular problem instance. 
To apply our proposed method (Generalist GCN DQN), we transform the estimated probabilities $\hat{\vp}$ into arrival rates $\Lambda$ same as before, and feed them into the neural network.

\input{tables/pracc_table}

\begin{figure*}[!tbp]
    \centering
    \includegraphics[width=\linewidth]{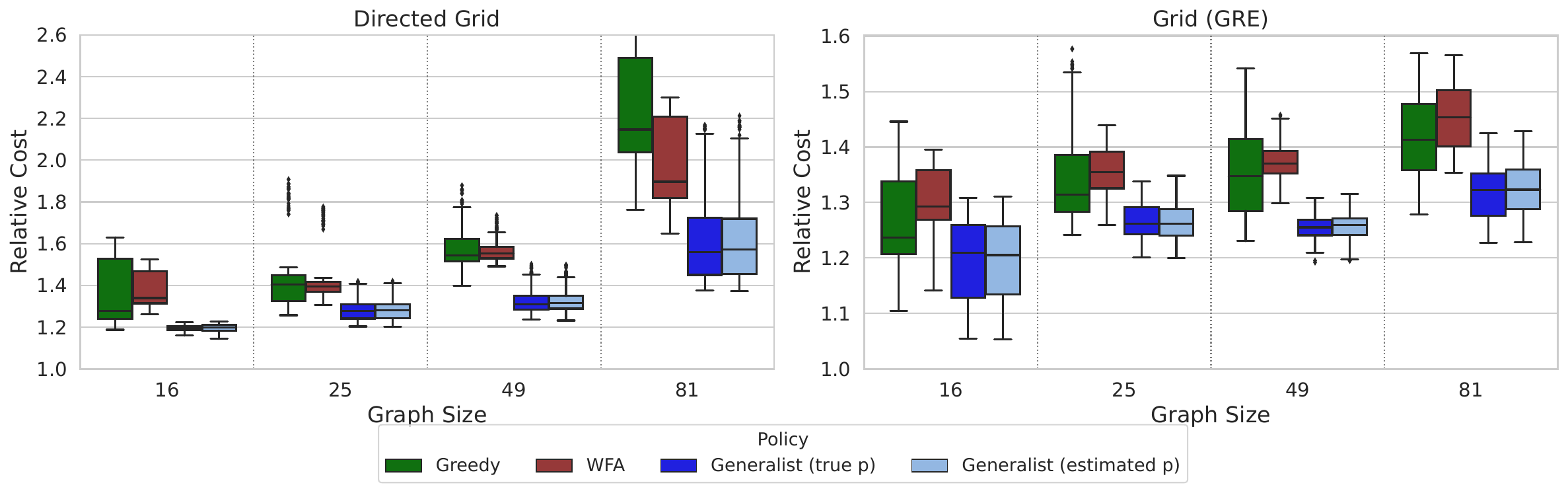}
    \caption{Episodic travel cost of various policies with unknown arrival probabilities, relative to the optimal offline solution (lower is better). Our generalist policy is evaluated both with the true arrival probabilities $\vp$ and with estimated arrival probabilities $\hat{\vp}$.}
    \label{fig:arrival}
\end{figure*}

\paragraph{Numerical Results}

We compare WFA to Generalist GCN DQN, providing the latter with estimated arrival probabilities $\hat{\vp}$ instead of ground-truth $\vp$. %
We do not include GCN DQN in this comparison since it has to be trained on a particular topology and arrival probability distribution, which means that it cannot be expected to generalize well when no information about arrival probabilities is available. 
This generalization capability can be expected only from Generalist GCN DQN. We also include the Greedy policy for comparison. The results, shown in Figure~\ref{fig:arrival}, once again highlight the superior performance of Generalist GCN DQN, clearly outperforming WFA.

\clearpage

%% file: tables/symbols.tex
\begin{table}[t]
\footnotesize
\centering
\caption{List of Symbols}
\label{table:symbols}
\renewcommand{\arraystretch}{1.15}
\begin{tabular}{l l} %
\toprule 
Symbol   & \multicolumn{1}{c}{Description}   \\    
\midrule
\multicolumn{2}{c}{$k$-Server Problem} \\
\midrule
\rowcolor{white} $\gG = \langle\gN, \gE\rangle$ & graph with set of nodes $\gN$ and set of (possibly directed) edges $\gE$ \\ %
$\ell_{uv}$ & length of edge $(u, v) \in \gE$ ($\ell_{uv} > 0$) \\
\rowcolor{white} $d(u, v)$ & shortest path distance from node $u$ to node $v$ \\ %
$n$ & number of nodes ($n = |\gN|$) \\
\rowcolor{white} $k$ & number of servers ($k \in \sN$) \\
$p_v$ & probability of a request arising at node $v \in \gN$ \\ %
\rowcolor{white} $\sigma^t$ & location of the request at time $t$ ($\sigma^t \in \gN$) \\ %
$x_i^t$ & location of server $i$ at time $t$ ($x_i^t \in \gN$) \\ %
\midrule
\multicolumn{2}{c}{Markov Decision Process} \\
\midrule
\rowcolor{white} $\gS$ & set of states ($\gS \ni \vs^t = \langle\vx^t, \sigma^t\rangle$) \\
$\gA$ & set of actions ($\gA = \{1, \dots, k\}$) \\
\rowcolor{white} $\rho$ & state transition function ($\rho: \gS \times \gA \times \gS \mapsto \sR$) \\
$r$ & reward function ($r(\vs^t, a) = -d(x^t_a, \sigma^t)$) \\
\rowcolor{white} $\pi$ & policy function ($\pi: \gS \mapsto \gA$) \\
\bottomrule
\end{tabular}
\end{table}

%% file: tables/locality_details.tex
\begin{table*}[!tbp]
\centering
\caption{Exact analysis on small instances (mean over 5 random graphs per row). Costs are given as the percentage above the cost of the optimal online policy. \emph{Non-greedy} is the fraction of decisions (weighted by the stationary distribution of the optimal policy) in which the optimal server is not the nearest one; \emph{Agreement} is the fraction of decisions in which our generalist policy selects the optimal server.}
\label{tab:locality_details}
\footnotesize
\begin{tabular}{lrrrrrrrrrr}
\toprule
Type & $n$ & $k$ & Decision states & Non-greedy & Greedy & $L=0$ & $L=2$ & $L=4$ & Ours & Agreement \\
\midrule
Grid (GRE) & 16 & 3 & 7,280 & 1.2\% & 6.35\% & 0.57\% & 0.08\% & 0.00\% & 1.38\% & 92.9\% \\
Grid (GRE) & 16 & 5 & 48,048 & 1.5\% & 16.31\% & 3.65\% & 0.12\% & 0.01\% & 4.25\% & 89.7\% \\
Grid (GRE) & 25 & 2 & 6,900 & 1.5\% & 2.27\% & 0.12\% & 0.08\% & 0.00\% & 0.62\% & 96.0\% \\
Grid (GRE) & 25 & 4 & 265,650 & 1.3\% & 6.13\% & 1.74\% & 0.40\% & 0.02\% & 1.56\% & 92.7\% \\
Grid (GRE) & 36 & 3 & 235,620 & 1.7\% & 3.26\% & 0.49\% & 0.33\% & 0.03\% & 1.22\% & 93.4\% \\
Grid (GRE) & 49 & 4 & 9,534,420 & 1.6\% & 3.81\% & 1.07\% & 0.78\% & 0.13\% & 1.29\% & 93.5\% \\
\hline
Random Tree & 16 & 3 & 7,280 & 3.8\% & 13.97\% & 0.70\% & 0.14\% & 0.00\% & 1.96\% & 94.5\% \\
Random Tree & 16 & 5 & 48,048 & 1.6\% & 17.26\% & 7.14\% & 0.31\% & 0.02\% & 7.14\% & 93.8\% \\
Random Tree & 25 & 2 & 6,900 & 4.0\% & 3.71\% & 0.02\% & 0.01\% & 0.01\% & 1.90\% & 95.1\% \\
Random Tree & 25 & 4 & 265,650 & 2.5\% & 8.73\% & 1.13\% & 0.58\% & 0.05\% & 0.96\% & 95.3\% \\
Random Tree & 36 & 3 & 235,620 & 4.4\% & 4.76\% & 0.23\% & 0.16\% & 0.04\% & 1.36\% & 94.2\% \\
Random Tree & 49 & 4 & 9,534,420 & 6.6\% & 7.37\% & 0.78\% & 0.60\% & 0.18\% & 1.65\% & 94.2\% \\
\bottomrule
\end{tabular}
\end{table*}

%% file: tables/locality_general.tex
\begin{table*}[!tbp]
\centering
\caption{Exact analysis on weighted and directed instances (125 instances in total). Costs are given as the percentage above the cost of the optimal online policy (mean over the instances of a row; \emph{max}: worst instance). \emph{Pairs checked} counts the combinations of decision states and pairs of servers, and \emph{Violations} those for which \cref{eq:pairwise} does not hold.}
\label{tab:locality_general}
\footnotesize
\begin{tabular}{lrrrrrrrrr}
\toprule
Type & Instances & $n$ & Pairs checked & Violations & Greedy & $L=1$ & $L=2$ & $L=2$ (max) & $L=4$ \\
\midrule
Grid (GRE), random lengths & 30 & 16--49 & 300{,}082{,}500 & 0 & 13.75\% & 0.63\% & 0.35\% & 4.79\% & 0.20\% \\
Directed grid, unit lengths & 30 & 16--49 & 300{,}082{,}500 & 0 & 13.96\% & 1.53\% & 0.63\% & 1.54\% & 0.07\% \\
Directed grid, random lengths & 30 & 16--49 & 300{,}082{,}500 & 0 & 21.99\% & 0.80\% & 0.52\% & 2.93\% & 0.12\% \\
Random tree, random lengths & 30 & 16--49 & 300{,}082{,}500 & 0 & 24.51\% & 4.83\% & 1.10\% & 7.78\% & 0.63\% \\
SF, real travel times & 3 & 24 & 1{,}408{,}704 & 0 & 3.16\% & 0.41\% & 0.17\% & 0.28\% & 0.00\% \\
EM, real travel times & 2 & 74 & 14{,}001{,}984 & 0 & 9.11\% & 0.15\% & 0.13\% & 0.25\% & 0.03\% \\
\bottomrule
\end{tabular}
\end{table*}

%% file: tables/ablation_generalist.tex
\begin{table}[!htbp]
\centering
\caption{Episodic travel cost of generalist policies with and without $Q^\textit{global}$, relative to the optimal offline solution (lower is better); graphs with more than 81 nodes are not seen during training.}
\label{tab:ablation_generalist}
\footnotesize
\begin{tabular}{lrll}
\toprule
Type & Size $n$ & With $Q^\textit{global}$ & Without $Q^\textit{global}$ \\
\midrule
\multirow[c]{4}{*}{Grid (GRE)}
 & 16 & \textbf{1.181 ± 0.042} & 1.192 ± 0.042 \\
 & 81 & \textbf{1.215 ± 0.011} & 1.258 ± 0.017 \\
 & 1024 & \textbf{1.223 ± 0.011} & 1.266 ± 0.015 \\
 & 4096 & \textbf{1.188 ± 0.011} & 1.220 ± 0.012 \\
\hline
\multirow[c]{4}{*}{Random Tree}
 & 16 & \textbf{1.127 ± 0.060} & 1.168 ± 0.051 \\
 & 81 & \textbf{1.207 ± 0.018} & 1.273 ± 0.027 \\
 & 1024 & \textbf{1.217 ± 0.015} & 1.354 ± 0.041 \\
 & 4096 & \textbf{1.179 ± 0.011} & 1.288 ± 0.021 \\
\bottomrule
\end{tabular}
\end{table}

%% file: tables/dueling.tex
\begin{table}[!htbp]
\centering
\caption{Episodic travel cost of our approach and of Dueling DQN with the same graph-convolution backbone, relative to the optimal offline solution (lower is better; mean $\pm$ standard deviation over independently trained policies: 10 for ours, 5 for Dueling DQN). Both were trained only on graphs with up to $n = 81$ nodes and $k = n/6$.}
\label{tab:dueling}
\footnotesize
\begin{tabular}{lrll}
\toprule
Graph & Size $n$ & Ours & Dueling DQN \\
\midrule
\multicolumn{4}{l}{\emph{Training sizes}} \\
EM & 74 & \textbf{1.235 $\pm$ 0.013} & 1.246 $\pm$ 0.012 \\
SF & 24 & 1.180 $\pm$ 0.009 & \textbf{1.175 $\pm$ 0.003} \\
Directed grid & 16 & \textbf{1.206 $\pm$ 0.010} & 1.211 $\pm$ 0.008 \\
Directed grid & 25 & \textbf{1.295 $\pm$ 0.010} & 1.303 $\pm$ 0.011 \\
Directed grid & 49 & \textbf{1.350 $\pm$ 0.013} & 1.351 $\pm$ 0.012 \\
Directed grid & 81 & 1.657 $\pm$ 0.048 & \textbf{1.621 $\pm$ 0.039} \\
Grid (GRE) & 16 & \textbf{1.197 $\pm$ 0.010} & 1.219 $\pm$ 0.015 \\
Grid (GRE) & 25 & 1.272 $\pm$ 0.012 & \textbf{1.269 $\pm$ 0.012} \\
Grid (GRE) & 49 & \textbf{1.246 $\pm$ 0.008} & 1.251 $\pm$ 0.011 \\
Grid (GRE) & 81 & \textbf{1.330 $\pm$ 0.011} & 1.337 $\pm$ 0.020 \\
\midrule
\multicolumn{4}{l}{\emph{Larger graphs}} \\
Directed grid & 1024 & \textbf{1.487 $\pm$ 0.019} & 1.497 $\pm$ 0.010 \\
Directed grid & 2025 & \textbf{1.422 $\pm$ 0.012} & 1.440 $\pm$ 0.013 \\
Grid (GRE) & 1024 & \textbf{1.333 $\pm$ 0.012} & 1.348 $\pm$ 0.014 \\
Grid (GRE) & 2025 & \textbf{1.302 $\pm$ 0.010} & 1.330 $\pm$ 0.017 \\
\midrule
\multicolumn{4}{l}{\emph{New road networks}} \\
Anaheim & 344 & \textbf{1.324 $\pm$ 0.010} & 1.325 $\pm$ 0.009 \\
Barcelona & 819 & \textbf{1.377 $\pm$ 0.016} & 1.379 $\pm$ 0.016 \\
Winnipeg & 893 & \textbf{1.356 $\pm$ 0.008} & 1.371 $\pm$ 0.019 \\
\bottomrule
\end{tabular}
\end{table}

%% file: tables/dueling_servers.tex
\begin{table*}[!tbp]
\centering
\caption{Episodic travel cost of our approach and of Dueling DQN with fewer ($k = n/12$) and more ($k = n/3$) servers than during training ($k = n/6$), relative to the optimal offline solution (lower is better; mean $\pm$ standard deviation over 3 independently trained policies with the same seeds for both approaches).}
\label{tab:dueling_servers}
\footnotesize
\begin{tabular}{lr|ll|ll}
\toprule
 & & \multicolumn{2}{c|}{$k = n/12$} & \multicolumn{2}{c}{$k = n/3$} \\
Graph & Size $n$ & Ours & Dueling DQN & Ours & Dueling DQN \\
\midrule
Directed grid & 25 & \textbf{1.165 $\pm$ 0.002} & 1.173 $\pm$ 0.007 & \textbf{1.469 $\pm$ 0.021} & 1.493 $\pm$ 0.035 \\
Directed grid & 49 & \textbf{1.245 $\pm$ 0.007} & 1.269 $\pm$ 0.006 & \textbf{1.545 $\pm$ 0.041} & 1.546 $\pm$ 0.050 \\
Directed grid & 81 & 1.444 $\pm$ 0.033 & 1.444 $\pm$ 0.027 & 1.996 $\pm$ 0.076 & \textbf{1.894 $\pm$ 0.098} \\
Directed grid & 1024 & \textbf{1.519 $\pm$ 0.025} & 1.544 $\pm$ 0.019 & \textbf{1.471 $\pm$ 0.023} & 1.540 $\pm$ 0.036 \\
\midrule
Grid (GRE) & 25 & \textbf{1.119 $\pm$ 0.002} & 1.127 $\pm$ 0.006 & \textbf{1.330 $\pm$ 0.013} & 1.369 $\pm$ 0.024 \\
Grid (GRE) & 49 & \textbf{1.221 $\pm$ 0.011} & 1.248 $\pm$ 0.013 & 1.447 $\pm$ 0.060 & \textbf{1.443 $\pm$ 0.027} \\
Grid (GRE) & 81 & \textbf{1.263 $\pm$ 0.015} & 1.290 $\pm$ 0.024 & \textbf{1.526 $\pm$ 0.064} & 1.534 $\pm$ 0.049 \\
Grid (GRE) & 1024 & \textbf{1.302 $\pm$ 0.016} & 1.361 $\pm$ 0.007 & \textbf{1.422 $\pm$ 0.056} & 1.443 $\pm$ 0.068 \\
\midrule
Anaheim & 344 & \textbf{1.299 $\pm$ 0.009} & 1.339 $\pm$ 0.031 & \textbf{1.401 $\pm$ 0.027} & 1.467 $\pm$ 0.069 \\
Barcelona & 819 & \textbf{1.320 $\pm$ 0.006} & 1.332 $\pm$ 0.021 & \textbf{1.504 $\pm$ 0.084} & 1.734 $\pm$ 0.176 \\
Winnipeg & 893 & \textbf{1.335 $\pm$ 0.008} & 1.424 $\pm$ 0.076 & \textbf{1.397 $\pm$ 0.030} & 1.483 $\pm$ 0.068 \\
\bottomrule
\end{tabular}
\end{table*}

%% file: tables/rl_algorithms.tex
\begin{table*}[!tbp]
\centering
\caption{Episodic travel cost of generalist policies trained with different RL algorithms, relative to the optimal offline solution (lower is better), on graphs with unit edge lengths (for EM and SF, only the topology of the real networks is used). The best RL variant in each row is shown in bold; Greedy is included for reference.}
\label{tab:rl_algorithms}
\footnotesize
\begin{tabular}{lrlllll}
\toprule
Type & Size $n$ & Greedy & DQN & Double DQN & Rainbow-style & PPO \\
\midrule
EM & 74 & 1.331 ± 0.015 & 1.221 ± 0.012 & \textbf{1.217 ± 0.012} & 1.365 ± 0.014 & 1.223 ± 0.010 \\
SF & 24 & 1.220 ± 0.012 & 1.172 ± 0.011 & \textbf{1.162 ± 0.008} & 1.257 ± 0.010 & 1.172 ± 0.009 \\
\hline
\multirow[c]{6}{*}{Grid (GRE)}
 & 16 & 1.231 ± 0.048 & 1.181 ± 0.042 & \textbf{1.175 ± 0.044} & 1.266 ± 0.035 & 1.184 ± 0.047 \\
 & 25 & 1.212 ± 0.023 & 1.161 ± 0.030 & \textbf{1.156 ± 0.030} & 1.230 ± 0.037 & 1.167 ± 0.033 \\
 & 49 & 1.274 ± 0.024 & 1.200 ± 0.012 & \textbf{1.195 ± 0.012} & 1.288 ± 0.025 & 1.202 ± 0.015 \\
 & 81 & 1.301 ± 0.020 & 1.215 ± 0.011 & \textbf{1.210 ± 0.013} & 1.321 ± 0.017 & 1.219 ± 0.013 \\
 & 1024 & 1.320 ± 0.015 & 1.223 ± 0.011 & \textbf{1.212 ± 0.012} & 1.322 ± 0.016 & 1.221 ± 0.012 \\
 & 4096 & 1.265 ± 0.012 & 1.188 ± 0.011 & \textbf{1.176 ± 0.010} & 1.279 ± 0.014 & 1.186 ± 0.011 \\
\hline
\multirow[c]{6}{*}{Random Tree}
 & 16 & 1.258 ± 0.033 & \textbf{1.127 ± 0.060} & 1.128 ± 0.059 & 1.130 ± 0.049 & 1.141 ± 0.079 \\
 & 25 & 1.234 ± 0.039 & 1.155 ± 0.041 & \textbf{1.154 ± 0.045} & 1.186 ± 0.050 & 1.169 ± 0.040 \\
 & 49 & 1.323 ± 0.037 & \textbf{1.200 ± 0.027} & 1.207 ± 0.025 & 1.251 ± 0.031 & 1.211 ± 0.027 \\
 & 81 & 1.337 ± 0.032 & \textbf{1.207 ± 0.018} & 1.213 ± 0.017 & 1.254 ± 0.021 & 1.224 ± 0.018 \\
 & 1024 & 1.365 ± 0.025 & \textbf{1.217 ± 0.015} & 1.234 ± 0.019 & 1.277 ± 0.021 & 1.237 ± 0.019 \\
 & 4096 & 1.292 ± 0.014 & \textbf{1.179 ± 0.011} & 1.191 ± 0.013 & 1.245 ± 0.017 & 1.195 ± 0.012 \\
\bottomrule
\end{tabular}
\end{table*}

%% file: tables/output_table_rebuttal_lins.tex
\begin{table}[!htbp]
\centering
\caption{Comparison of MLP DQN and the approach of \citet{lins2019deep}: episodic travel cost relative to the optimal offline solution (lower is better).}
\label{tab:MLPDQNvsLins}
\footnotesize
\begin{tabular}{lrll}
\toprule
Type & Size $n$ & MLP DQN & \citet{lins2019deep} \\
\midrule
\multirow[c]{3}{*}{Grid (GRE)} & 16 & \textbf{1.182 ± 0.042} & 1.227 ± 0.061 \\
 & 49 & \textbf{1.324 ± 0.025} & 2.309 ± 0.107 \\
 & 81 & \textbf{1.459 ± 0.060} & 4.168 ± 0.157 \\
\hline
\multirow[c]{3}{*}{Random Tree} & 16 & \textbf{1.122 ± 0.051} & 1.189 ± 0.040 \\
 & 49 & \textbf{1.359 ± 0.069} & 2.260 ± 0.252 \\
 & 81 & \textbf{1.477 ± 0.066} & 3.370 ± 0.332 \\
\bottomrule
\end{tabular}
\end{table}

%% file: tables/wfa_window.tex
\begin{table}[!htbp]
\centering
\caption{Episodic travel cost of WFA with different history lengths (number of most recent requests considered), relative to the optimal offline solution (lower is better; mean over 25 episodes per graph and over 5 graphs per row for the grids, with the protocol of \cref{tab:results}); the results in the paper use 100 requests. --: not run (too slow).}
\label{tab:wfa_window}
\footnotesize
\setlength{\tabcolsep}{4pt}
\begin{tabular}{lrrrrrrr}
\toprule
Graph & $n$ & 25 & 50 & 100 & 200 & 400 & Greedy \\
\midrule
SF & 24 & 1.258 & 1.254 & 1.254 & 1.254 & 1.254 & 1.200 \\
EM & 74 & 1.538 & 1.434 & 1.374 & 1.364 & -- & 1.343 \\
Directed grid & 16 & 1.381 & 1.380 & 1.380 & 1.380 & 1.380 & 1.363 \\
Directed grid & 25 & 1.452 & 1.448 & 1.448 & 1.448 & 1.448 & 1.458 \\
Directed grid & 49 & 1.588 & 1.576 & 1.572 & 1.573 & 1.573 & 1.583 \\
Directed grid & 81 & 2.162 & 2.126 & 2.116 & 2.114 & -- & 2.340 \\
Grid (GRE) & 16 & 1.295 & 1.292 & 1.292 & 1.292 & 1.292 & 1.262 \\
Grid (GRE) & 25 & 1.365 & 1.360 & 1.359 & 1.359 & 1.359 & 1.353 \\
Grid (GRE) & 49 & 1.463 & 1.394 & 1.374 & 1.373 & 1.373 & 1.360 \\
Grid (GRE) & 81 & 1.629 & 1.524 & 1.454 & 1.435 & -- & 1.417 \\
\bottomrule
\end{tabular}
\end{table}

%% file: tables/large_baselines.tex
\begin{table}[!htbp]
\centering
\caption{Episodic travel cost of WFA, Lins et al., Greedy, and our generalist policy on large graphs and on new road networks, relative to the optimal offline solution (lower is better). Since WFA is too slow to run on all episodes of these graphs, all methods are evaluated on the same subset of episodes (\emph{Ep.}: number of episodes of 4000 requests); for our approach, the mean over 10 independently trained policies.}
\label{tab:large_baselines}
\footnotesize
\setlength{\tabcolsep}{4pt}
\begin{tabular}{lrrrrrr}
\toprule
Graph & $n$ & Ep. & WFA & Lins et al. & Greedy & Ours \\
\midrule
Directed grid & 1024 & 5 & 2.156 & 17.60 & 1.899 & \textbf{1.469} \\
Grid (GRE) & 1024 & 5 & 1.807 & 18.31 & 1.417 & \textbf{1.335} \\
Directed grid & 2025 & 1 & 2.213 & 21.20 & 1.867 & \textbf{1.474} \\
Grid (GRE) & 2025 & 1 & 1.742 & 19.80 & 1.361 & \textbf{1.294} \\
Anaheim roads & 344 & 25 & 1.628 & 8.69 & 1.499 & \textbf{1.324} \\
Barcelona roads & 819 & 10 & 1.798 & 12.26 & 1.407 & \textbf{1.378} \\
Winnipeg roads & 893 & 10 & 1.785 & 17.45 & 1.388 & \textbf{1.353} \\
\bottomrule
\end{tabular}
\end{table}

%% file: tables/lins_large.tex
\begin{table}[!htbp]
\centering
\caption{Episodic travel cost of Lins et al.\ on large graphs, relative to the optimal offline solution (lower is better; all 25 episodes of each of the 5 graphs per row). Lins et al.\ train one model for each test graph, with either the same number of environment transitions as our generalist policy (600k) or ten times as many (6M); \emph{Min.}: training time per graph in minutes on two CPU cores (600k/6M). For reference, Greedy and our generalist policy (mean over 10 independently trained policies).}
\label{tab:lins_large}
\footnotesize
\setlength{\tabcolsep}{4pt}
\begin{tabular}{lrrrrrr}
\toprule
 & & \multicolumn{2}{c}{Lins et al.} & & & \\
Graph & $n$ & 600k & 6M & Min. & Greedy & Ours \\
\midrule
Directed grid & 1024 & 17.64 & 17.83 & 38/381 & 1.904 & \textbf{1.487} \\
Grid (GRE) & 1024 & 18.35 & 18.42 & 38/369 & 1.428 & \textbf{1.333} \\
Directed grid & 2025 & 22.73 & -- & 96 & 1.746 & \textbf{1.422} \\
Grid (GRE) & 2025 & 22.52 & -- & 95 & 1.367 & \textbf{1.302} \\
Directed grid & 4096 & 28.01 & -- & 173 & 1.538 & \textbf{1.327} \\
Grid (GRE) & 4096 & 28.91 & -- & 180 & 1.288 & \textbf{1.256} \\
\bottomrule
\end{tabular}
\end{table}

%% file: tables/runs.tex
\begin{table*}[!tbp]
\centering
\caption{Variation across independently trained policies: episodic travel cost relative to the optimal offline solution (lower is better), mean $\pm$ standard deviation across training runs of the mean cost over all episodes of a row (protocol of \cref{tab:results}). GCN DQN and MLP DQN: 5 runs per graph (one of which is reported in \cref{tab:results}). Ours: the policy reported in \cref{tab:results} (one run), and independently trained policies (\emph{Runs}: number of runs) whose checkpoints are selected on validation graphs that are separate from all test graphs.}
\label{tab:runs}
\footnotesize
\begin{tabular}{lrllllr}
\toprule
Type & Size $n$ & GCN DQN & MLP DQN & Ours (\cref{tab:results}) & Ours (new runs) & Runs \\
\midrule
EM & 74 & 1.235 $\pm$ 0.007 & 1.424 $\pm$ 0.033 & 1.224 & 1.235 $\pm$ 0.013 & 10 \\
\midrule
SF & 24 & 1.177 $\pm$ 0.005 & 1.202 $\pm$ 0.005 & 1.176 & 1.180 $\pm$ 0.009 & 10 \\
\midrule
Directed grid & 16 & 1.166 $\pm$ 0.003 & 1.165 $\pm$ 0.001 & 1.195 & 1.206 $\pm$ 0.010 & 10 \\
Directed grid & 25 & 1.253 $\pm$ 0.005 & 1.259 $\pm$ 0.005 & 1.285 & 1.295 $\pm$ 0.010 & 10 \\
Directed grid & 49 & 1.366 $\pm$ 0.012 & 1.407 $\pm$ 0.013 & 1.332 & 1.350 $\pm$ 0.013 & 10 \\
Directed grid & 81 & 1.832 $\pm$ 0.032 & 1.757 $\pm$ 0.048 & 1.642 & 1.657 $\pm$ 0.048 & 10 \\
Directed grid & 1024 & -- & -- & 1.460 & 1.487 $\pm$ 0.019 & 10 \\
Directed grid & 2025 & -- & -- & 1.405 & 1.422 $\pm$ 0.012 & 10 \\
Directed grid & 4096 & -- & -- & 1.314 & 1.327 $\pm$ 0.006 & 10 \\
\midrule
Grid (GRE) & 16 & 1.167 $\pm$ 0.003 & 1.163 $\pm$ 0.001 & 1.190 & 1.197 $\pm$ 0.010 & 10 \\
Grid (GRE) & 25 & 1.262 $\pm$ 0.006 & 1.270 $\pm$ 0.002 & 1.268 & 1.272 $\pm$ 0.012 & 10 \\
Grid (GRE) & 49 & 1.230 $\pm$ 0.006 & 1.353 $\pm$ 0.011 & 1.254 & 1.246 $\pm$ 0.008 & 10 \\
Grid (GRE) & 81 & 1.337 $\pm$ 0.011 & 1.607 $\pm$ 0.017 & 1.319 & 1.330 $\pm$ 0.011 & 10 \\
Grid (GRE) & 1024 & -- & -- & 1.328 & 1.333 $\pm$ 0.012 & 10 \\
Grid (GRE) & 2025 & -- & -- & 1.313 & 1.302 $\pm$ 0.010 & 10 \\
Grid (GRE) & 4096 & -- & -- & 1.251 & 1.256 $\pm$ 0.009 & 10 \\
\bottomrule
\end{tabular}
\end{table*}

%% file: tables/table_app_unit.tex
\begin{table*}[!tbp]
\centering
\caption{Episodic travel cost relative to the optimal offline solution (lower is better) on graphs with unit edge lengths (for EM and SF, only the topology of the real networks is used).}
\label{tab:results_unit}
\footnotesize
\setlength{\tabcolsep}{3.5pt}
\resizebox{\textwidth}{!}{%
\begin{tabular}{lrlllllll}
\toprule
{Type} & {Size $n$} & {Harmonic} & {Balance} & {Greedy} & {WFA} & {MLP DQN} & {GCN DQN} & {Generalist GCN DQN} \\
\midrule
EM & 74 & 3.020 ± 0.039 & 1.783 ± 0.030 & 1.331 ± 0.015 & 1.396 ± 0.014 & 1.447 ± 0.019 & 1.234 ± 0.013 & \textbf{1.214 ± 0.012} \\
\hline
SF & 24 & 1.994 ± 0.023 & 1.520 ± 0.020 & 1.220 ± 0.012 & 1.280 ± 0.010 & 1.211 ± 0.011 & \textbf{1.169 ± 0.011} & 1.175 ± 0.011 \\
\hline
\multirow[c]{7}{*}{\rotatebox{90}{Grid (GRE)}}
 & 16 & 1.780 ± 0.094 & 1.484 ± 0.023 & 1.231 ± 0.048 & 1.275 ± 0.048 & 1.182 ± 0.042 & \textbf{1.169 ± 0.038} & 1.174 ± 0.040 \\
 & 25 & 2.063 ± 0.071 & 1.567 ± 0.036 & 1.212 ± 0.023 & 1.266 ± 0.031 & 1.188 ± 0.030 & \textbf{1.161 ± 0.035} & 1.163 ± 0.030 \\
 & 49 & 2.831 ± 0.045 & 1.721 ± 0.031 & 1.274 ± 0.024 & 1.331 ± 0.021 & 1.324 ± 0.025 & 1.206 ± 0.014 & \textbf{1.200 ± 0.013} \\
 & 81 & 3.589 ± 0.084 & 1.772 ± 0.029 & 1.301 ± 0.020 & 1.387 ± 0.018 & 1.459 ± 0.060 & 1.234 ± 0.013 & \textbf{1.215 ± 0.014} \\
 & 1024 & 11.003 ± 0.227 & 1.808 ± 0.033 & 1.320 ± 0.015 & - & - & - & \textbf{1.215 ± 0.012} \\
 & 2025 & 14.678 ± 0.264 & 1.748 ± 0.026 & 1.305 ± 0.016 & - & - & - & \textbf{1.204 ± 0.011} \\
 & 4096 & 19.287 ± 0.337 & 1.652 ± 0.024 & 1.265 ± 0.012 & - & - & - & \textbf{1.180 ± 0.011} \\
\hline
\multirow[c]{7}{*}{\rotatebox{90}{Random Tree}}
 & 16 & 1.849 ± 0.121 & 1.562 ± 0.050 & 1.258 ± 0.033 & 1.315 ± 0.023 & 1.122 ± 0.051 & \textbf{1.114 ± 0.039} & 1.128 ± 0.051 \\
 & 25 & 2.078 ± 0.139 & 1.668 ± 0.060 & 1.234 ± 0.039 & 1.313 ± 0.053 & 1.176 ± 0.050 & 1.151 ± 0.039 & \textbf{1.149 ± 0.040} \\
 & 49 & 2.619 ± 0.120 & 1.837 ± 0.038 & 1.323 ± 0.037 & 1.417 ± 0.043 & 1.359 ± 0.069 & 1.217 ± 0.025 & \textbf{1.199 ± 0.026} \\
 & 81 & 3.170 ± 0.174 & 1.916 ± 0.032 & 1.337 ± 0.032 & 1.454 ± 0.033 & 1.477 ± 0.066 & 1.229 ± 0.022 & \textbf{1.205 ± 0.018} \\
 & 1024 & 6.052 ± 0.243 & 1.995 ± 0.038 & 1.365 ± 0.025 & - & - & - & \textbf{1.217 ± 0.016} \\
 & 2025 & 6.734 ± 0.249 & 1.918 ± 0.037 & 1.348 ± 0.022 & - & - & - & \textbf{1.206 ± 0.016} \\
 & 4096 & 7.125 ± 0.276 & 1.765 ± 0.027 & 1.292 ± 0.014 & - & - & - & \textbf{1.179 ± 0.012} \\
\bottomrule
\end{tabular}%
}
\end{table*}

%% file: tables/table_app_trees_weighted.tex
\begin{table*}[!tbp]
\centering
\caption{Episodic travel cost relative to the optimal offline solution (lower is better) on random trees with random edge lengths.}
\label{tab:results_trees_weighted}
\footnotesize
\setlength{\tabcolsep}{3.5pt}
\resizebox{\textwidth}{!}{%
\begin{tabular}{lrlllllll}
\toprule
{Type} & {Size $n$} & {Harmonic} & {Balance} & {Greedy} & {WFA} & {MLP DQN} & {GCN DQN} & {Generalist GCN DQN} \\
\midrule
\multirow[c]{7}{*}{\rotatebox{90}{Random Tree}}
 & 16 & 2.144 ± 0.346 & 1.739 ± 0.137 & 1.317 ± 0.367 & 1.250 ± 0.137 & \textbf{1.142 ± 0.104} & 1.160 ± 0.125 & 1.153 ± 0.108 \\
 & 25 & 2.292 ± 0.235 & 1.798 ± 0.086 & 1.429 ± 0.232 & 1.341 ± 0.080 & \textbf{1.181 ± 0.079} & 1.208 ± 0.064 & 1.242 ± 0.065 \\
 & 49 & 2.865 ± 0.181 & 1.993 ± 0.074 & 1.517 ± 0.204 & 1.487 ± 0.084 & 1.417 ± 0.069 & 1.315 ± 0.075 & \textbf{1.311 ± 0.065} \\
 & 81 & 3.486 ± 0.243 & 2.082 ± 0.055 & 1.596 ± 0.149 & 1.541 ± 0.054 & 1.575 ± 0.063 & 1.394 ± 0.093 & \textbf{1.352 ± 0.060} \\
 & 1024 & 7.087 ± 0.468 & 2.134 ± 0.049 & 1.532 ± 0.048 & - & - & - & \textbf{1.331 ± 0.033} \\
 & 2025 & 7.732 ± 0.422 & 1.987 ± 0.040 & 1.456 ± 0.031 & - & - & - & \textbf{1.296 ± 0.024} \\
 & 4096 & 7.966 ± 0.409 & 1.763 ± 0.031 & 1.328 ± 0.020 & - & - & - & \textbf{1.225 ± 0.014} \\
\bottomrule
\end{tabular}%
}
\end{table*}

%% file: tables/table_app_directed_unit.tex
\begin{table*}[!tbp]
\centering
\caption{Episodic travel cost relative to the optimal offline solution (lower is better) on random directed grids with unit edge lengths.}
\label{tab:results_directed_unit}
\footnotesize
\setlength{\tabcolsep}{3.5pt}
\resizebox{\textwidth}{!}{%
\begin{tabular}{lrlllllll}
\toprule
{Type} & {Size $n$} & {Harmonic} & {Balance} & {Greedy} & {WFA} & {MLP DQN} & {GCN DQN} & {Generalist GCN DQN} \\
\midrule
\multirow[c]{7}{*}{\rotatebox{90}{Directed Grid}}
 & 16 & 1.854 ± 0.073 & 1.461 ± 0.037 & 1.309 ± 0.096 & 1.306 ± 0.091 & 1.163 ± 0.046 & \textbf{1.154 ± 0.038} & 1.168 ± 0.036 \\
 & 25 & 2.051 ± 0.063 & 1.531 ± 0.027 & 1.334 ± 0.059 & 1.349 ± 0.035 & 1.217 ± 0.025 & 1.206 ± 0.032 & \textbf{1.201 ± 0.031} \\
 & 49 & 2.971 ± 0.146 & 1.647 ± 0.030 & 1.426 ± 0.049 & 1.431 ± 0.049 & 1.349 ± 0.029 & 1.289 ± 0.034 & \textbf{1.249 ± 0.025} \\
 & 81 & 3.871 ± 0.233 & 1.731 ± 0.038 & 1.805 ± 0.227 & 1.649 ± 0.095 & 1.571 ± 0.087 & 1.477 ± 0.146 & \textbf{1.320 ± 0.061} \\
 & 1024 & 11.486 ± 0.250 & 1.759 ± 0.035 & 1.619 ± 0.042 & - & - & - & \textbf{1.314 ± 0.022} \\
 & 2025 & 15.199 ± 0.333 & 1.720 ± 0.031 & 1.517 ± 0.038 & - & - & - & \textbf{1.276 ± 0.021} \\
 & 4096 & 19.712 ± 0.410 & 1.630 ± 0.026 & 1.393 ± 0.022 & - & - & - & \textbf{1.230 ± 0.012} \\
\bottomrule
\end{tabular}%
}
\end{table*}

%% file: tables/pracc_table.tex
\begin{table*}[!tbp]
\centering
\caption{Episodic travel cost with unknown arrival probabilities, relative to the optimal offline solution (lower is better). Our generalist policy is evaluated both with the true arrival probabilities $\vp$ and with arrival probabilities $\hat{\vp}$ estimated from the requests observed so far.}
\label{tab:SelectedAlgorithms}
\footnotesize
\begin{tabular}{lrllll}
\toprule
Type & Size $n$ & Greedy & WFA & Generalist (true $\vp$) & Generalist (estimated $\hat{\vp}$) \\
\midrule
EM & 74 & 1.343 ± 0.016 & 1.374 ± 0.018 & 1.224 ± 0.013 & \textbf{1.218 ± 0.015} \\
\hline
SF & 24 & 1.200 ± 0.013 & 1.254 ± 0.009 & \textbf{1.176 ± 0.010} & 1.178 ± 0.011 \\
\hline
\multirow[c]{4}{*}{Directed Grid}
 & 16 & 1.363 ± 0.145 & 1.380 ± 0.081 & \textbf{1.195 ± 0.016} & 1.196 ± 0.018 \\
 & 25 & 1.458 ± 0.192 & 1.448 ± 0.145 & \textbf{1.285 ± 0.055} & 1.286 ± 0.055 \\
 & 49 & 1.583 ± 0.115 & 1.572 ± 0.061 & \textbf{1.332 ± 0.066} & 1.333 ± 0.065 \\
 & 81 & 2.340 ± 0.480 & 2.116 ± 0.458 & \textbf{1.642 ± 0.245} & 1.649 ± 0.251 \\
\hline
\multirow[c]{4}{*}{Grid (GRE)}
 & 16 & 1.262 ± 0.080 & 1.292 ± 0.077 & 1.190 ± 0.078 & \textbf{1.189 ± 0.078} \\
 & 25 & 1.353 ± 0.095 & 1.359 ± 0.039 & 1.268 ± 0.035 & \textbf{1.267 ± 0.037} \\
 & 49 & 1.360 ± 0.087 & 1.374 ± 0.033 & \textbf{1.254 ± 0.022} & 1.255 ± 0.025 \\
 & 81 & 1.417 ± 0.072 & 1.454 ± 0.059 & \textbf{1.319 ± 0.047} & 1.325 ± 0.045 \\
\bottomrule
\end{tabular}
\end{table*}